\documentclass[11pt]{article}
\usepackage[margin=1in]{geometry}
\usepackage[T1]{fontenc}
\usepackage[utf8]{inputenc}
\usepackage{lmodern}
\usepackage{microtype}
\usepackage{booktabs}
\usepackage{tabularx}
\usepackage{array}
\usepackage{graphicx}
\usepackage{longtable}
\usepackage{listings}
\usepackage{xcolor}
\usepackage[hidelinks]{hyperref}
\hypersetup{pdftitle={Gleaner: A Searchable Catalogue of What a Large AI-Written Proof Leaves Behind}, pdfauthor={Keyao Shen, Junzhe Shi, Yuan Gan}, pdfkeywords={AI-generated mathematics, formal proofs, Lean, Mathlib}}
\usepackage{url}
\newcolumntype{Y}{>{\raggedright\arraybackslash}X}
\newcolumntype{P}[1]{>{\raggedright\arraybackslash}p{#1\textwidth}}
\newcolumntype{R}[1]{>{\raggedleft\arraybackslash}p{#1\textwidth}}
\newcommand{\code}[1]{\texttt{#1}}
\title{Gleaner: A Searchable Catalogue of What a Large AI-Written Proof Leaves Behind\\[4pt]
\large A framework, with the Lean proof of the Riemann Hypothesis as the case study}
\author{\makebox[\textwidth][c]{\setlength{\tabcolsep}{0pt}\begin{tabular}{@{}*{3}{>{\centering\arraybackslash}p{0.33\textwidth}}@{}}
Keyao Shen & Junzhe Shi & Yuan Gan\\[2pt]
\small University of California, Berkeley & \small University of California, Berkeley & \small Quotr AI\\
\small Berkeley, CA, USA & \small Berkeley, CA, USA & \small Emeryville, CA, USA\\
\small\texttt{keyao\_shen@berkeley.edu} & \small\texttt{junzhe@berkeley.edu} & \small\texttt{yuan@quotr.ai}
\end{tabular}}}
\date{}

\newcommand{\repolink}{\url{https://github.com/gleaner-project/gleaner}}
\newcommand{\cardslink}{\url{https://huggingface.co/datasets/gleaner-project/riemann-hypothesis-cards}}
\newcommand{\corelink}{\url{https://huggingface.co/datasets/gleaner-project/riemann-hypothesis-first-release-core}}
\begin{document}
\maketitle

\begin{abstract}
Artificial intelligence (AI) systems can now produce mathematical proofs millions of lines long, consuming substantial computational resources and energy. When the knowledge generated along the way remains inaccessible, future research risks wasting energy by repeating work that has already been done. The proof of the Riemann Hypothesis released in November 2026, written as code that the program Lean checks, illustrates this challenge: its first release contains 17.4 million lines and about 825,000 theorems, without source comments or a searchable index. We estimate that producing it used up to the annual electricity of about 160 US households. We introduce Gleaner, an open-source framework and release procedure that turns large AI-generated formal artifacts into searchable catalogues. Gleaner combines dependency analysis, the proof checker and language models to record what each theorem states, what its reuse requires, whether existing mathematical libraries already have it, and which applied fields rely on it. Releasers run it once; researchers and their AI assistants search the catalogue and reuse theorems with their proofs. Applied to the Riemann Hypothesis proof, Gleaner catalogues over 81,000 theorems, most of which can be taken out with their proofs. For the facts that 30 applied fields rely on, it reports whether the proof holds each one, and it finds some stated in full, such as Hadamard's inequality, used in post-quantum cryptography. With the catalogue, AI agents find most of the theorems they are asked for, more often than from the source with a search tool. By making knowledge recovery part of releasing AI-generated research, Gleaner aims to reduce redundant computation and turn individual scientific discoveries into cumulative knowledge for human researchers and future AI systems.
\end{abstract}


\smallskip\noindent\textbf{Code and data:} Code: \repolink. Catalogue of the case: \cardslink. Tables of the first release of the case: \corelink.

\section{Introduction}
\label{sec:intro}

The work on the way to a large goal leaves behind much that is used more widely than the goal itself, and others can use it only when someone records it item by item. When people send rockets into space, the destination is space, yet materials, devices and software made on the way later reach medicine, transport and household goods. Since 1976 the US space agency NASA has kept a record of such technologies in its Spinoff programme, more than 2,000 of them so far \cite{nasa}. The record says what each item is, what it does and who uses it, and through it other industries find them. Mathematics shows the same pattern. Asked why he did not try to prove Fermat's Last Theorem, Hilbert is reported to have answered: why kill the goose that lays the golden eggs \cite{bell}. His point was that a great problem keeps producing new mathematics for as long as it is open. In mathematics written by people, the record of what is produced on the way is usually written by the authors: they name a lemma, state it on its own, and explain in papers and textbooks what it says and where it is used.

The Lean proof of the Riemann Hypothesis walked this whole road at once, and what it produced on the way lacks that record. Some terms are needed first. A mathematical proof is usually written as an article and confirmed by readers. A proof can also be written as code: every definition and every step of reasoning has a strict form and is handed to a program that checks each step. Such a program is called a proof assistant, and Lean is one of them \cite{lean4}. A proof written this way is called a formal proof. On 20 November 2026 a Lean proof of the Riemann Hypothesis was released, the work of a mathematician together with the artificial intelligence (AI) system Claude \cite{alpoge}. It has 175,187 files and 17.4 million lines. On the way to its last theorem it proves about 825,000 other theorems, and the last theorem depends on about 635,000 of them. On the next day the Lean developers and the organisation that maintains the Lean mathematical library stated that the proof passes the Lean check \cite{joint}. None of this content has a description. The first release has 1,062,453 definitions and theorems in 175,187 source files, and the files hold no comment of any kind; there is no index. A week later the community published a rewrite for human readers. It has 478,591 lines, 2.8\% of the first release. Measurements by others show that this version was written anew and was not selected from the earlier content \cite{takamatsu2}: of the 871,784 declarations of a branch that volunteers had consolidated from the first release, 101 have a counterpart in the rewrite by name or by statement. The content that stayed behind includes things that others can use. One example is an inequality that cryptography relies on, Hadamard's inequality: the absolute value of the determinant of a square matrix is at most the product of the lengths of its rows. In the proof it is a theorem at line 14 of one file, named \code{det\_norm\_le\_prod\_rows}, with no description. The same fact is proved in three more theorems, in other files and under other names.

This is not an isolated case: several artifacts of this kind became public in 2026 (Table~\ref{tab:artifacts}). By a large AI artifact we mean an artifact that an AI system wrote, that a program checks, and whose size is beyond what a person can read through; it can be a formal proof or a code base. Among the artifacts of 2026, the formalisation of Fermat's Last Theorem has about 13 million lines \cite{flt} and the proof of the Riemann Hypothesis has 17.4 million. For comparison, Mathlib, the mathematical library of Lean that people review line by line, reached 2 million lines in October 2025 after eight years of work \cite{mathlibsize}; the formalisation of Fermat's Last Theorem took 11 days and the proof of the Riemann Hypothesis about six weeks. Producing such artifacts is costly. We estimate that producing the proof of the Riemann Hypothesis took up to about 1,700 megawatt-hours of electricity, the yearly electricity of about 160 US households at about 10.5 megawatt-hours per household and year (Appendix~\ref{app:energy}). This cost has been paid. It is repaid when the content on the way is used. Funders and laboratories have begun to invest in the use of what AI produces: in October 2026 the Simons Foundation, Anthropic and OpenAI committed 15 million US dollars in funding and resources to help mathematicians evaluate and use results obtained with AI \cite{simons}.

\begin{table*}[t]
\caption{Large AI-written formal artifacts made public in 2026, with the size that the releasers or a survey report \cite{mathinc,flt,openains,liu,leanpool,axiomcfsg,alpoge}.}
\label{tab:artifacts}
\small
\setlength{\tabcolsep}{4pt}\begin{tabularx}{\textwidth}{>{\raggedright\arraybackslash}p{0.11\textwidth}>{\raggedright\arraybackslash}p{0.10\textwidth}Y>{\raggedright\arraybackslash}p{0.21\textwidth}>{\raggedright\arraybackslash}p{0.17\textwidth}}
\toprule
When & Released by & Content & Size of the Lean code & Note \\
\midrule
March 2026 & Math, Inc. & formalisation of the sphere packing theorems in dimensions 8 and 24 & about 200,000 lines & known theorems \\
September 2026 & Anthropic & formalisation of Fermat's Last Theorem & about 13 million lines & known theorem \\
September 2026 & OpenAI & finite-time blow-up for the forced three-dimensional Navier-Stokes equations & about 230,000 lines; 641,073 together with the case of the Euler equations, as archived in Lean Pool & new result, for the equations with a force term \\
October 2026 & OpenAI & 722 mathematical manuscripts in 372 families of results, written by a model & manuscripts in natural language & about half unverified at release \\
October 2026 & Axiom Math & formalisation of the classification of finite simple groups & 43.1 million lines & known theorem; written in 24 days \\
November 2026 & Alp\"oge and Claude & the Riemann Hypothesis and the generalised Riemann hypothesis for Dirichlet $L$-functions & 17.4 million lines in 175,187 files & new result; the case of this paper \\
\bottomrule
\end{tabularx}
\end{table*}

The content produced on the way is still in the repository; what is missing is a record of it item by item, which we call a catalogue. For each item, a catalogue answers the questions that a reader would ask: what it says; where it is; whether it can be taken out and used alone, and what must come along; whether the public library already has it; and which fields can use it. In our case this record is missing: the source has no comments, there is no index, and nothing says whether a theorem can be used on its own. Klowden and Tao point out that a proof written to pass formal verification can do so and still give less insight into the surrounding mathematics than a reader expects \cite[Section~4.4]{klowdentao}. The consequences can be measured. Among the 81,025 theorems of the case that can be read without the proof's own concepts, 183 are named \code{main}, so a name does not find a theorem; and 3,799 have a statement that is word for word the statement of another, with one statement proved 12 times.

\begin{figure*}[t]
\centering
\includegraphics[width=\textwidth]{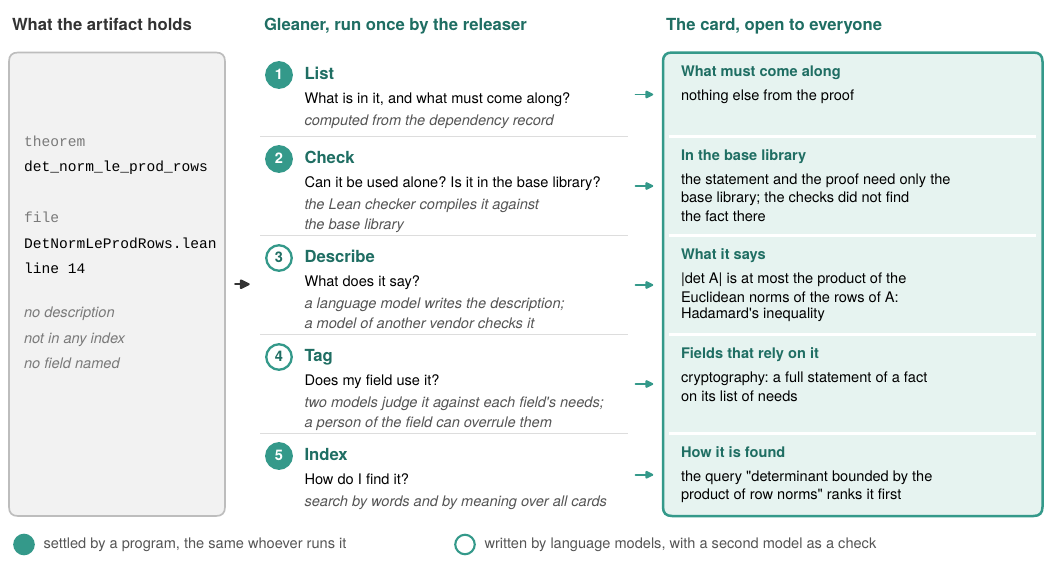}
\caption{Each step of Gleaner answers a question that a reader would ask and writes the answer on a card. Left: all that the artifact holds for one theorem of the case study. Middle: the steps, with the question each one answers and who gives the answer; a filled number marks a step whose answer a program settles, and an open number a step whose answer language models write, with a second model as a check. Right: the card of that theorem, one entry for each step.}
\label{fig:spine}
\end{figure*}

Gleaner adds this catalogue by program and asks the authors to write nothing more (Figure~\ref{fig:spine}). A gleaner is a person who walks a field after the harvest and gathers the ears of grain that were left on the ground. Proving the main theorem is the harvest, the hundreds of thousands of theorems proved on the way are the ears left behind, and our tool gathers them. The inputs that Gleaner needs are already in a release. Every item has a name and is a definition or a theorem; we call such an item a declaration. The program that checks the items is there, and anyone can run it again; we call it the checker. While it checks, the checker records which declaration uses which; we call these records the dependencies. And the artifact builds on a public library.

This public library is what we call the base library, and it is where Gleaner draws its line. People who write proofs in Lean do not begin with the integers. Integers, real numbers, functions, matrices and the checked theorems about them are kept in a public library that a community maintains and in which every change is reviewed. The library is called Mathlib \cite{mathlib}, and it holds about 140,000 definitions and about 300,000 theorems \cite{mathlibstats}. A new proof imports Mathlib and uses its definitions and theorems directly. The proof of the Riemann Hypothesis does the same and depends directly on Mathlib alone. We call the public library that an artifact builds on its base library: the artifact is built on top of it, and it is a stock of definitions and theorems ready to be cited. For a code base, the base library is the standard library of the language together with the third-party libraries in common use. Mathlib is public, and everyone who uses Lean can import it. A theorem that can be written with the concepts of Mathlib alone can be read and cited by anyone who uses Lean, with nothing else from this proof. A theorem that uses concepts that the proof invented can be read elsewhere only if those concepts are carried along. So Gleaner asks the same thing of every item: how far is it from the base library?

Each step of Gleaner answers a question of a reader and writes the answer on the card of the theorem. A card is a record of the catalogue, like a card of a library catalogue, with one card for each theorem. The step \emph{list} answers what is in the artifact and what must come along with an item, and it is computed from the dependencies. The step \emph{check} answers whether an item can really be written with the base library alone, and the checker gives the answer; it also looks for the item in the base library, and the checker confirms each match that is found. The step \emph{describe} answers what an item says; a language model writes the description and a model of another vendor checks it. The step \emph{tag} answers which fields can use an item; language models judge, a stronger model judges the pairs in doubt against the formal statement, and the view of a person of the field stands above every model. The step \emph{index} answers how to find an item. This works because the questions that matter most have definite answers, and the answers lie in what the artifact carries. What must come along is computed from the dependencies that the checker recorded. Whether an item can be used alone is settled by the checker, with the same result whoever runs it, and the checker confirms each match with the base library that a search or a model finds. Language models do what they are good at: they put formal content into plain words and propose candidates for each field. On our case the catalogue cost about 68 US dollars, and writing all its descriptions took less than a thousandth of the electricity that producing the artifact took (Appendix~\ref{app:energy}), so a releaser can add a catalogue to every release.

The users of Gleaner are the releasers of artifacts and the readers of catalogues, and each comes with a question of their own and uses Gleaner in a way of their own. We separate finding a result from taking it. To \emph{find} a result is to learn whether the artifact holds a checked statement of a fact, what it says and where it is; every user needs this. To \emph{take} a result is to put a theorem with its proof into one's own formal work; this requires working in a proof assistant, carrying along what the card names, and a licence that permits copying the source. A releaser is a laboratory or team that releases a large AI artifact. Their question is how others can use what the artifact holds beside its main result, and they run Gleaner before the release and publish the catalogue with the artifact. People who work in a proof assistant, and the AI agents that work for them, ask whether the lemma they need has already been proved. They search the catalogue with a sentence, read the card to see what must come along and whether the base library has the fact, and take the theorem out with its proof. Maintainers of the base library open a list of the theorems that were not found in the base library, ordered by how often the artifact itself uses them. Researchers of the artifact's own field, who in our case are number theorists, ask how the proof reaches its conclusion and which published results it uses. They start at the main theorem and read backwards level by level. Researchers and engineers of other fields, for example cryptography or control, ask whether the proof holds anything for their field. They open the page of their field and read its first paragraph, which says how many of the mathematical facts that the field relies on have a full statement in the proof, how many a special case, and for how many no match was found, so that one paragraph tells them whether to read further.

As an example, consider a researcher who is writing the security proof of a lattice-based cryptosystem in Lean. She opens the page of cryptography, sees that Hadamard's inequality has a full statement, and follows the link to the card of \code{det\_norm\_le\_prod\_rows}: a description in plain words, the file and the line, the note that nothing else of the proof must come along, and the note that the checks did not find the fact in the base library. She gives the file and the line to a script and receives a Lean file of 25 lines with the theorem and its proof, which compiles in her project.

We use the proof of the Riemann Hypothesis as the case study and release the catalogue; the contributions of this paper are the framework with its implementation, the catalogue of the case, and the measurements and lessons from the case. We chose this proof because it is large and new and has no direct connection to applied fields, which makes it a demanding test. For people who work in a proof assistant and for AI agents, the catalogue holds a card for each of 81,025 theorems that can be written with the base library alone. For 58,143 of them the proof needs only the base library as well. Of 300 such theorems drawn at random, a script took 299 out with their proofs into files that compile. Two AI agents that were given only this paper answered none of 25 lookup questions; given the catalogue they answered 19 and 20. As a comparison we let models prove such theorems again: each theorem proved again cost between 0.05 and 0.17 US dollars, and in the harder class 61 of 100 theorems were not proved. For researchers of the field, the theorems that the main theorem depends on are arranged in 52 levels by their distance from it, and the first six levels hold 13 theorems. The proof names 460 published results, and its five main results use 252 of them. For researchers and engineers of other fields, each of 930 facts that 30 applied fields rely on has an answer. The screening found a candidate full statement for 26 of them, in 14 fields, and for 19 of these Lean compiles a formal statement of the fact with a proof; four fields have neither a full statement nor a special case. Starting from the published results, the theorems near the main theorem and the proof's own definitions, 616 items in all, two models both name 260 links between an item and a field, across 20 fields. For releasers, building the whole catalogue cost about 68 US dollars, once, for all users. 

The theorems that can be taken out alone are mostly textbook facts, which now exist in a checked formal version. The new mathematics of the proof lies near the main theorem and carries many concepts of the proof, and for it the catalogue is a way in. The catalogue does not judge whether a result is new; it records whether the base library was found to have it.

Section~\ref{sec:framework} presents the framework and its users, Section~\ref{sec:case} the case and what our conclusions rest on, Section~\ref{sec:data} the catalogue of the case, which is the public data, Section~\ref{sec:results} the results, Section~\ref{sec:related} related work, and Section~\ref{sec:conclusion} the conclusion and outlook. A reader who wants the data can start at Table~\ref{tab:data}.

\section{Gleaner: the framework}
\label{sec:framework}

Gleaner adds a catalogue to a large artifact written by an AI system. For each item the catalogue records what a reader needs in order to use it: where it is, what it says, what else must come along when it is taken out, and who could use it. Gleaner adds this afterwards, by a program, from what the artifact already carries, including its checker, the program that verifies each item mechanically. Figure~\ref{fig:spine} follows one theorem of our case study through the steps. Each step answers a question that a reader would ask and writes its answer on the card of the theorem. Table~\ref{tab:framework} lists the inputs, the steps and the output, and Table~\ref{tab:users} the users.

\begin{table*}[t]
\caption{Inputs, steps and output of Gleaner. The third column says each item in plain words; for a step it gives the question of a reader that the step answers.}
\label{tab:framework}
\small
\begin{tabularx}{\textwidth}{llYY}
\toprule
 & In the framework & In plain words & In the case study (a Lean proof) \\
\midrule
Input & declarations & every named item of the artifact & definitions and theorems \\
Input & checker & the program that verifies whether an item holds & the Lean compiler \\
Input & dependencies & the record, kept by the checker, of which item uses which & references recorded by the compiler \\
Input & base library & the shared library that the artifact builds on & Mathlib \\
Step 1 & list & What is in it, and what must come along? & computed from the dependencies \\
Step 2 & check & Can it be used alone? Is it in the base library? & compile without the artifact's definitions; library search \\
Step 3 & describe & What does it say? & a language model writes, a second one checks \\
Step 4 & tag & Does my field use it? & language models; pairs in doubt go to a stronger model; a person of the field can overrule them \\
Step 5 & index & How do I find it? & cards, pages by field, packs for AI assistants, search \\
Output & catalogue & one card for each item that can be used alone & one card for each standalone theorem \\
\bottomrule
\end{tabularx}
\end{table*}

\paragraph{What Gleaner needs:} Gleaner asks little of an artifact. It needs the named items, which we call declarations; the dependencies between them; a checker; and a base library. The base library is the library that everyone in the community shares and that the artifact builds on. It matters because an item that can be written with the base library alone can be read and cited by everyone who uses that library, with nothing of the artifact attached. Every step of Gleaner therefore asks the same thing of an item: how far is it from the base library?

\paragraph{Step 1, list: what is in the artifact, and what must come along with an item?} Each declaration becomes one row: its name, whether it is a definition or a theorem, and its file and lines. The hard part is what must come along. A theorem that mentions a concept of the artifact cannot be read elsewhere unless the definition of that concept comes with it. For each declaration Gleaner computes what must come along as sets of items. The statement set holds the items of the artifact that are needed to write the statement. The proof set holds the items needed to carry the proof as well. A declaration with an empty statement set is called standalone: its statement can be written with the base library alone. The word has nothing to do with independence in logic. The statement set and the proof set are kept apart because they differ widely. Many theorems have a statement that anyone can read and a proof that draws on a large part of the artifact, and a reader who wants to cite the result needs only the first set. Each set is computed by following the dependencies to the end. The dependencies are a record made by the checker, so the sets are exact. The same computation yields the main line, which is every theorem that the main result depends on, arranged in levels by the number of steps from the main result; the concepts, which are the definitions of the artifact that other statements need, ordered by how many need them; and the named statements, which are results from the literature that the artifact writes down as propositions. This step uses no language model. For the theorem of Figure~\ref{fig:spine} the statement set is empty, so its card says that nothing of the proof must come along.

\paragraph{Step 2, check: can the item really be used alone, and does the base library already have it?} These questions have definite answers, and Gleaner gives them to the checker. To confirm that a theorem is standalone, Gleaner removes every definition of the artifact and lets the checker compile the statement against the base library. It then puts the original proof back and compiles again, and asks the checker which axioms the theorem uses, that is, which unproved starting assumptions it rests on. A theorem that passes carries a mark: its proof needs only the base library. Such a theorem can be taken out by a reader who works with the same checker. A script writes it with its proof into a file that imports the base library alone, and compiles the file to confirm. Whether the text may be copied is a matter of the licence of the artifact. A statement can also depend on a hypothesis that is written elsewhere, for example at the head of a section; Gleaner reads the section of every theorem and records such hypotheses with it. To see whether the base library already has the fact, the checker first searches the base library for a declaration that proves the statement directly, and then tries one step of general automation. A statement that the search proves is in the library. A statement that one step of automation proves follows from the library in one step. Failure shows nothing, because the same fact in another form is found by neither, so the card says ``not found by the checks'' and never ``absent''. For the theorems that readers care about most, a deeper lookup follows: a language model names the declaration of the base library that it takes to be the same fact and writes a short proof from it, and the checker is the judge. A declaration that the model names without a proof that compiles is kept as a pointer for the reader and is not counted as a finding. Theorems that the checks did not find, ordered by how often the artifact itself uses them, form a list for the maintainers of the base library. For the theorem of Figure~\ref{fig:spine}, the statement and the proof compile on the base library alone, and neither the checks nor the deeper lookup found the fact in the base library.

\paragraph{Step 3, describe: what does the item say?} The name of an item often does not say what the item states; the theorem of Figure~\ref{fig:spine} is an example. A language model writes a short description in plain language for each item. The description can be right only if the model is given everything the statement rests on. A standalone statement is enough by itself. A statement that mentions concepts of the artifact must come with their definitions, and a statement with a hypothesis written elsewhere must come with that hypothesis. A model of another vendor then checks each description against the statement, and the verdict is kept on the card, so that a reader knows which descriptions to read with the statement at hand. The card of the theorem of Figure~\ref{fig:spine} now says what its name does not: the absolute value of the determinant of a complex square matrix is at most the product of the Euclidean norms of its rows, which is Hadamard's inequality.

\paragraph{Step 4, tag: does my field use it?} Asking a model what a given theorem is good for fails for almost every theorem, because the knowledge of use lies in the field that uses a fact and not in the fact. Gleaner therefore connects the artifact to applied fields from both ends. The search from the field starts with a list: for each field, the facts it relies on are drafted in the words of the field, each with a source. We call such a fact a need of the field. The list does not depend on any artifact; it is written once and serves every artifact. Each need is then looked up among the cards, and the answer is a full statement, a special case, only a lemma that a proof could use, or no match found. ``No match found'' is an answer too: it tells the reader that the screening of the cards found no theorem for that fact. The search from the artifact starts where the artifact does its own work. These places are the results from the literature that the artifact relies on, the theorems of its main line and its most needed definitions. They carry definitions of the artifact and have no card. For each of them, models are asked which fields use it. Named results from the literature are known to a model, so this question can be answered where the question about an arbitrary lemma cannot. The theorem of Figure~\ref{fig:spine} is found from the field: cryptography lists Hadamard's inequality among its needs, and the card records that the theorem is a full statement of it.

A sentence in plain language and a formal statement are different things, and this step is where the difference does harm. A need written as a sentence can omit a hypothesis of the theorem it names, or be false as written. A result that the artifact writes down as a proposition is not thereby proved in it. Gleaner guards against each. Two stronger models check every need of every list, and a need that both find imprecise is restated with all its hypotheses; a theorem is then compared with the restated need. Each result from the literature is marked as proved in the artifact, derived there from hypotheses, or only stated. The judgements are ordered by cost. Two small models of different vendors judge every candidate, and only what both accept counts. Pairs in doubt go to a stronger model that judges against the formal statement. The review of a person of the field stands above every model, and is recorded with a name, a date and a reason.

\paragraph{Step 5, index: how do I find it?} Each standalone item becomes a card with its name, its place, what must come along, what the checks found in the base library, its description and its fields. Around the cards Gleaner builds the entries that different readers use. A page for each field opens with the answer: how many of the needs of the field have a full statement, a special case or no match found. A pack for each field holds everything the screening connects to the field, in a form that a person can hand to an AI assistant together with a question. Search by words needs no model and tells the reader when nothing matches well. A reader who works in a proof assistant reads a statement and takes a theorem out from the command line. A reader who types ``determinant bounded by the product of row norms'' into the search by words gets the theorem of Figure~\ref{fig:spine} as the first result.

\paragraph{Why this works:} Every question goes to the party best placed to answer it. Gleaner does not judge whether an item holds; that is the task of the checker. What must come along is read from the record of the checker. Questions with a definite answer go to the checker, and the answer is the same whoever runs it. Language models do what they are good at, which is to put formal text into plain words and to propose candidates; because they err, their output carries the verdict of a second model, the part in doubt goes to a stronger model, and a person of the field can overrule every model. The second model comes from another vendor, because a model of another family catches more of a model's errors than a second call of the same model, as measured on the outputs of vision-language models \cite{fsr}. Cheap models are used where the volume is large and strong models where it is small and the consequences are large. Each step costs less than producing the artifact did, so a releaser can run Gleaner with every release. The later steps are optional: the first step alone yields a report that can be released with the artifact.

\paragraph{Users:} Table~\ref{tab:users} lists the users of Gleaner, with the question each one comes with, how each one uses Gleaner, what each one receives, and where to start in the data of the case study. The first row is the releaser, who runs Gleaner. The other rows are readers of the catalogue.

\begin{table*}[t]
\caption{The users of Gleaner and how each one uses it. The last column names the file or command of the case study to start from.}
\label{tab:users}
\footnotesize\setlength{\tabcolsep}{4pt}
\begin{tabularx}{\textwidth}{>{\raggedright\arraybackslash}p{0.12\textwidth}>{\raggedright\arraybackslash}p{0.14\textwidth}Y>{\raggedright\arraybackslash}p{0.15\textwidth}>{\raggedright\arraybackslash}p{0.24\textwidth}}
\toprule
Who & The question & How they use Gleaner & What they receive & Where to start \\
\midrule
A releaser: a laboratory or team that releases a large AI artifact & How can others use what my artifact holds beside its main result? & Before the release, run the first step, which needs only the declarations and the dependencies; run the later steps as needed; publish the catalogue with the artifact and go through the release checklist & The catalogue, and a report of what each step processed and what it cost & \code{gleaner\_core.py}, \code{examples/tiny}, the release checklist \\
People who work in a proof assistant, and the AI agents that work for them & Has the lemma I need already been proved? & Search with a sentence; read the card for what must come along and whether the base library has the fact; read the Lean statement; take the theorem out with its proof and compile it in their own project & A checked theorem with its proof, or the answer ``no match found'' & \code{gleaner\_query.py search}, \code{gleaner\_query.py statement}, \code{gleaner\_take.py} \\
Maintainers of the base library & Which facts does this artifact need again and again that were not found in the base library? & Open the list of theorems not found in the base library, ordered by how often the artifact uses them; for a candidate, look at the result of the deeper lookup first & Candidates for the base library, each with what has been checked & \code{library\_gaps.md}, \code{tags/library\_lookup.csv} \\
Researchers of the artifact's own field & How does the proof reach its conclusion, and which published results does it use? & Start at level 0 of the main line and read backwards; read the list of named published results and the table of concepts & The path back from the conclusion, with the place and a plain description of every theorem on it & \code{main\_line.md}, \code{published/statements.md}, \code{concepts\_top1000.md} \\
Researchers and engineers of other fields & Does the proof hold anything for my field? & Open the page of the field and read its first paragraph; read the part on the route of the proof; hand the pack of the field to an AI assistant and ask further & An answer for every need of the field, including ``no match found'', and the published results that the field also uses & \code{fields/README.md}, the page of the field, \code{fields/packs/} \\
\bottomrule
\end{tabularx}
\end{table*}

\paragraph{What a releaser adds:} A releaser makes all of this cheaper and more useful by releasing the following with the artifact: a licence, without which others may publish only names, places and their own descriptions; the exact version and the names of the main results; the dependencies, so that the first step needs no compilation; the place where results from the literature are stated; the computation that was used; and a place and a format for corrections. The recommendations of the mathematical community \cite{agmai} ask for formalisation, archiving and disclosure of models and process; this list adds what makes the content beside the main result findable.

\paragraph{Beyond proofs:} The framework needs declarations, dependencies, a checker and a base library, and nothing that is special to mathematics. For a code base the checker is the compiler with the tests, and the base library is the standard library with common third-party libraries. Appendix~\ref{app:code} reports the first step on a code base written by AI agents.

\section{Case study: the artifact, and what the checker guarantees}
\label{sec:case}

Our case is the Lean proof of the Riemann Hypothesis that was released in November 2026. This section says what the artifact is, which of its versions each step ran on, and what this paper relies on. We do not judge the proof. Every conclusion of this paper rests on a narrower fact, that certain theorems pass the Lean checker, and each such fact is stated with who checked it.

\paragraph{What is proved, and by whose check:} The main theorem, \texttt{riemannHypothesis}, has as its statement the proposition \texttt{RiemannHypothesis} of Mathlib and takes no hypothesis; this is read directly from the source files that state the main results.
The other main results state the same fact for the Riemann zeta function in explicit form and the generalised Riemann hypothesis for Dirichlet $L$-functions. The check of the whole proof is that of its releasers, and the community has checked the proof again with an independent implementation of the checker \cite{joint,sutherland}. The proof relies on results from the literature, and it writes each of them down as a named proposition, 460 in all. Writing a result down is not proving it. For 190 of the 460 the proof holds a theorem with exactly that statement; for 207 it holds a theorem that derives the result from hypotheses; 63 are only stated or mentioned. The main results use 252 of them, 187 through a theorem with exactly the statement and 65 through a derivation. Whether a named proposition matches the result in the literature is a question for a reader of that literature; we list the propositions so that it can be asked.

We checked the cards ourselves: in the consolidated version, the statements of 81,025 theorems compile against Mathlib alone. With the original proof put back, 58,143 of them still compile. Lean reports that 57,867 of these use only its standard axioms (\texttt{propext}, \texttt{Classical.choice} and \texttt{Quot.sound}) and 276 use no axiom; none uses the axiom by which Lean marks a proof that was left out with the keyword \texttt{sorry}. The reliability of a card is therefore written on the card and does not move with the standing of the main theorem.

\paragraph{Versions:} The proof is public in more than one version, and each number in this paper names the version it comes from. The first release, of 20 November 2026, has 175,187 files, 17.4 million lines and 1,062,453 declarations, of which 825,378 are theorems; it carries no licence. Its dependency graph was published by Axiomatic AI as a dataset \cite{axiomatic}, so the first step runs on it, and the main line, the concepts and the named statements come from it. The consolidated version is the result of the community merging files: 58,947 source files and 569,589 theorem statements, again without a licence. The second step needs source, so it runs there, and the cards, the descriptions, the tags and the search come from it. The readable edition \cite{grhlean} is a rewrite by others under the Apache 2.0 licence, with 18,222 theorems and lemmas. Numbers of different versions are never divided by one another. Because the first two versions have no licence, the public data holds names, places, derived values and our own descriptions, and no source text; a reader fetches a statement from the source repository with a command of the query tool.

\paragraph{Base library and models:} The base library is Mathlib at the commit that the consolidated version pins, of 19 November 2026; the consolidated version uses Lean v4.37.0-rc1. ``Not found in the base library'' always refers to that commit. Descriptions were written by Claude Haiku 5.5 and checked by GPT-6 Luna, and the same two models gave the first judgement of every candidate. The lists of needs were drafted by Gemini 4 Hydrogen and reviewed by Claude Sonnet 5.5, except the list of cryptography, which Claude Fable 5.2 drafted, Claude Sonnet 5.5 reviewed and a draft by Gemini 4 Hydrogen extended; every need was then checked by Claude Opus 5.5 and GPT-6.2 Sol, and Claude Opus 5.5 judged the pairs in doubt against the Lean statement. The deeper lookup in the base library was run with Claude Sonnet 5.5 and again with GPT-6.2 Sol, and a result counts only when Lean compiles the proof. Search by meaning uses Qwen3-Embedding-8B, which turns text into vectors, and Qwen3-Reranker-8B, which reorders the first results. All calls to language models were made between 20 November and 11 December 2026; the scripts in the repository name the model and the settings of each call, and Appendix~\ref{app:prompts} gives the requests.

\section{The catalogue of the case: the public data}
\label{sec:data}

The public data is the catalogue of the proof of the Riemann Hypothesis: a card for each theorem that can be written with the base library alone, together with the main line, the named published results, descriptions of the concepts, the needs of 30 applied fields with their answers, and files for AI assistants (Table~\ref{tab:data}). The table is also a guide. Each row starts from a question of a reader and names the part of the data that answers it, its size, who produced it, the version of the proof it comes from, and the file to open.

{\footnotesize\setlength{\tabcolsep}{3pt}
\begin{longtable}{P{0.12}P{0.12}P{0.14}P{0.21}P{0.10}P{0.20}}
\caption{The public data. Each row starts from a question of a reader. ``First'' is the first release of the proof, ``consolidated'' the version that the community consolidated (Section~\ref{sec:case}).}\label{tab:data}\\
\toprule
You want to know & Part of the data & Size & Produced and checked by & Version & Open \\
\midrule
\endfirsthead
\multicolumn{6}{l}{\emph{Table~\ref{tab:data}, continued}}\\
\toprule
You want to know & Part of the data & Size & Produced and checked by & Version & Open \\
\midrule
\endhead
\midrule
\multicolumn{6}{r}{\emph{Continued on the next page}}\\
\endfoot
\bottomrule
\endlastfoot
What is in the proof & table of declarations, with what each one must carry along & 1,062,453 declarations, 15.3 million dependencies & computation; identical on two machines & first & \code{ATLAS.md} \\
Whether a result is there, where, and what must come along & cards & 81,025 & the checker confirms that the statement needs the base library alone & consolidated & \code{gleaner\_query.py search}, \code{cards.\allowbreak parquet} \\
What it says & descriptions in plain language & 81,025 cards, 20,000 concepts & a language model writes; a model of another vendor checks: 89.3\% and 75.8\% judged faithful & consolidated, first & card fields \code{gloss}, \code{gloss\_check} \\
Whether the base library already has it & overlap check, deeper lookup & 4.7\% proved by library search and 4.7\% by one step of automation; 72 of 290 cards certified by the deeper lookup & library search, automation and a language model propose; the checker confirms each match & consolidated & card fields \code{overlap}, \code{library\_match} \\
How to use it in my own Lean project & theorems whose proof needs only the base library, and the script that takes them out & 58,143; 299 of 300 sampled theorems compile after being taken out & the checker; the script compiles the file it wrote & consolidated & \code{gleaner\_take.py}, card fields \code{proof\_standalone}, \code{proof\_axioms} \\
What was not found in the base library & theorems not found in the base library, ordered by how often the proof uses them & 68,004; 833 are used by 10 or more declarations & computation and the checker; ``not found'' is the result of the checks & consolidated; use counts from the first release & \code{library\_gaps.md} \\
How the proof reaches its conclusion & main line & 52 levels; levels 0 to 5 hold 13 theorems & computation; descriptions by a language model & first & \code{main\_line.md} \\
Which published results it uses & named published results & 460 & computation; descriptions by a language model & first & \code{published/\allowbreak statements.md} \\
Whether the facts my field relies on are there & needs of the fields and their answers & 30 fields, 930 needs: 26 full statements, 108 special cases, 411 lemma only, 385 no match found & two small models; 344 pairs in doubt judged again by a stronger model against the Lean statement & consolidated & the page of the field under \code{fields/} \\
What on the route of the proof concerns my field & published results, theorems near the main theorem and definitions of the proof, with the fields that use them & 616 items; 260 links named by both models, in 20 fields & two language models, from titles and descriptions; each published result is marked as proved, derived from hypotheses, or only stated & first & the page of the field, part ``On the route of the proof'' \\
How to hand my field to an AI assistant & packs & 30 packs, 3,352 records & generated by script from the data above & consolidated & \code{fields/packs/} \\
How to start & a guide of one page & & says who produced each kind of content and how far to trust it & & \code{USING.md} \\
What an AI agent should read first & entry files and the facts file & 683 facts & generated by script from the data & & \code{llms.txt}, \code{facts.json} \\
How to report an error or extend the needs of my field & corrections and reviews & & signed, dated, with a reason & & \code{CONTRIBUTING.md} \\
\end{longtable}}

\paragraph{Who produced what:} Every part of the data says who produced it, so that a reader can judge how far to rely on it. Computation produced the table of declarations, the statement sets and proof sets, the main line and the list of named published results; they follow from the dependency table and came out identical on two machines. Lean produced the answers to whether a statement needs the base library alone, whether the theorem still compiles with its proof put back, which axioms it uses, what the search of the base library and one step of automation find, and whether a short proof from the deeper lookup compiles; these answers are the same whoever runs the check. Language models produced the descriptions, the judgement of each need and the first drafts of the needs; every description carries the verdict of a model of another vendor. Stronger models checked every sentence of the needs, proposed a precise statement where the sentence was imprecise, and judged the pairs in doubt again. Candidates that the models judged to be full statements were then read against the Lean statement, and each carries a conclusion and a reason.

\paragraph{How the data was made:} The data is generated by scripts from public inputs: the public repositories of the proof and the dependency table that Axiomatic AI published \cite{axiomatic}. Every file can be generated again, and the record of the runs with the cost of every step is public. When the artifact changes, anyone can regenerate the whole catalogue for about 68 US dollars.

\paragraph{Access and licence:} A reader starts from what they have. With a browser alone, a reader opens the page of a field, the main line and the list of published results, and searches and filters the data on its web page. With Python, a reader searches the cards locally with the query tool, which uses the standard library of Python only. With Lean, a reader finds a card, runs the script with the file and the line from the card, and receives a Lean file that holds the theorem with its original proof and imports the base library alone; the script fetches the one source file it needs from the repository of the proof, and with a built copy of the base library it also compiles the file and reports the result. With an AI assistant, a reader hands over the pack of a field together with a question. The code is at \repolink, and the data at \cardslink\ and \corelink. The descriptions, tags and derived fields that we wrote are released under CC BY 4.0, and the code under the Apache License 2.0. The first release and the consolidated version of the proof carry no licence, so the data holds no source text and every card links to the source. A reader who takes a theorem out should note that it was checked on the version of the base library named on the card, that whether the text may go into a public project depends on the licence of the source, and that theorems in different files can share a name, so that theorems are taken out one by one or file by file.

\paragraph{Further uses:} The data also supports research beyond the lookups above, and Section~\ref{sec:results} gives our results as a starting point: retrieval of formal theorems from queries in natural language; tests of AI agents that look things up for a user; proving again theorems whose statements are given; deciding whether a theorem states a given need; and bringing results into the base library. The data can be corrected and extended. Every change is signed and dated and carries a reason, the judgements of models and the conclusions of people are kept apart, and a later correction does not overwrite the earlier record (Appendix~\ref{app:data}).

\section{Results on the case}
\label{sec:results}

On the case, every step of Gleaner ran and wrote its part of the catalogue, for about 68 US dollars in all; this section follows the steps in order. Each part has the question of a reader as its title, says how the step was run on the case, gives the answer with its main numbers, and adds examples; further numbers are in Appendix~\ref{app:numbers} and in the public data. The scope of the results is stated here once. The full case is the proof of the Riemann Hypothesis; on a code base we ran the first step (Appendix~\ref{app:code}). Cards exist for the theorems that can be written with the base library alone; every other declaration is in the table of declarations with what it must carry along. We chose the 30 fields, and language models drafted their needs. The cost of proving a theorem again is measured for the two easier classes and extrapolated for the others. No releaser has yet run Gleaner at release; we ran it on an artifact that others had released.

\begin{figure}[t]
\centering
\includegraphics[width=0.5\textwidth]{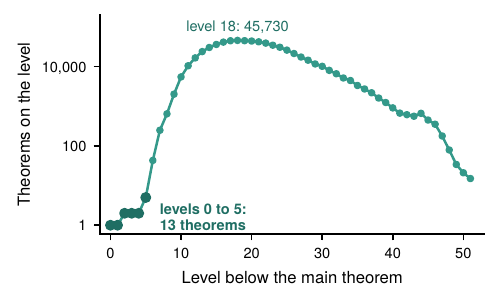}
\caption{The path from the main theorem starts with 13 theorems and widens to 45,730 on level 18. Number of theorems on each level of the main line of the first release; level 0 is the main theorem.}
\label{fig:mainline}
\end{figure}

\paragraph{List: what is in the proof, and how does it reach its conclusion?} Gleaner lists all 1,062,453 declarations with what each must carry along; about one theorem in seven can be written with the base library alone; and the path back from the main theorem begins with 13 theorems (Figure~\ref{fig:mainline}). This step ran on the first release, from the published dependency table \cite{axiomatic}, which has 15.3 million dependencies. Of the 825,378 theorems, 111,239 have an empty statement set, which is 13.5\% and gives the one in seven. For 56.4\% of the theorems the statement set has at most 10 declarations, so more than half of the theorems need few definitions to be read elsewhere. The proof introduces 128,956 concepts, that is, definitions that the statement of another declaration needs. A small part of them opens most statements. Gleaner groups the declarations that have the same statement set, since they can be used with the same definitions; 590,270 declarations belong to a group, and for 74.6\% of them the statement set holds one of the 5,000 most used concepts, for 86.8\% one of the 20,000 most used. We wrote a description for each of these 20,000 concepts.

The main line, which is every theorem that the main theorem depends on, has 52 levels, numbered 0 to 51, and holds 634,620 theorems, 76.9\% of all. Its first six levels are narrow, with 1, 1, 2, 2, 2 and 5 theorems, 13 together. Level 6 has 43 theorems, and the widest level, level 18, has 45,730. A reader who starts with 13 theorems sees the skeleton of the proof. As an example of what the main line shows: the main theorem follows from the proposition that the $L$-function of every Dirichlet character has no zero with real part greater than one half, and this proposition follows from further ones, among them the existence of Galois representations attached to a class of automorphic representations over CM fields and the existence of the local Langlands correspondence.
 A reader who does not know these terms still sees what is on offer: a path back from the conclusion on which every theorem has a name, a place, a description and a list of what it must carry along.

The same step lists the literature that the proof uses: 460 named published results, of which the five main results use 252 (Section~\ref{sec:case}). Of the 43 theorems on level 6, 17 have the form ``given a set of propositions from the literature, a named published result follows'', for example resolution of singularities in characteristic zero.

\paragraph{Check: which theorems can really be used alone, and does the base library already have them?} The checker confirms that 81,025 theorems can be written with the base library alone and that for 58,143 of them the proof needs only the base library as well; for 7,621 the search of Lean or one step of automation obtains the statement from the base library directly. This step ran on the consolidated version, from source, with the Lean compiler as the checker. The number of cards arises as follows. The consolidated version has 569,589 theorem statements. With every definition of the proof removed, 81,300 statements still pass, which is 14.3\%. Reading the section of each theorem shows that 1,026 of them, 1.3\%, take a hypothesis that is written elsewhere, and for 275 of these the hypothesis uses a concept of the proof, so they are not standalone. Subtracting 275 from 81,300 leaves 81,025 theorems, each with a card. With the original proof put back, 58,143 of the 81,025 still pass, 71.8\%; the axioms that Lean reports for them are in Section~\ref{sec:case}. Of the other 22,882, nearly all fail because the proof cites another theorem or definition of the proof, and for 2 the check returned no result, which the cards record as a failure.

We measured separately whether this holds for a single theorem taken by itself: of 300 theorems drawn at random from the 58,143, each compiled with only its own file, all 300 pass, and the 95\% interval for the true share is 98.7\% to 100\%. Whether the script that takes theorems out works was measured as well. We developed the script on one sample and measured on a fresh one. Of 300 theorems taken out one by one, 299 compile, with a 95\% interval of 98.1\% to 99.9\%. Of 200 files drawn at random, each with all its theorems of this kind taken out together, 561 theorems in all, all 200 files compile. For the theorem of Figure~\ref{fig:spine} the script writes a file of 25 lines that compiles.

Whether the base library already has a fact is answered first by checks on all cards and then by a deeper lookup. On all 81,025 cards we ran the search of Lean, which looks in the base library for a theorem that proves the statement directly, and one step of general automation. The search succeeds for 3,840 cards, 4.7\%, and one step of automation for a further 3,781, also 4.7\%, together 7,621 or 9.4\%. This is a lower bound, because these checks do not recognise the same fact in another form. The deeper lookup ran on the cards that answer a need of a field as a full statement or a special case. We ran it with two models. The first run, with Claude Sonnet 5.5, covered 280 cards, and for 42 of them the short proof compiles. The second run, with GPT-6.2 Sol, covered 259 cards, and for 58 the proof compiles. The runs cover mostly the same cards, 290 in all, and 72 of these are certified: 28 in both runs, 30 in the second run only and 14 in the first run only, and 28, 30 and 14 add up to 72. The checks on all cards had found 7 of the 72. Of the other 218 cards, for 50 the model named a theorem of the base library that exists and the short proof did not compile, which the data records as a pointer; for 154 the model said that the base library has no such theorem; and for 14 the name that the model gave was not found or was not looked up. Examples show the outcomes. Certified: a nonzero polynomial has at most as many roots as its degree, for which the base library has a more general theorem. A pointer: the relation between the volume of a sublattice of a lattice and its index, for which the model named a nearby theorem of the base library and judged it a special case of the theorem of the proof; no short proof compiled, and the card says that the base library has a nearby theorem of different generality. Not found: Hadamard's inequality of Figure~\ref{fig:spine}, in neither run.

The theorems that were not found in the base library form a list for its maintainers. The list starts from the 73,404 cards that the checks did not find, leaves out the 65 that the deeper lookup certified, and keeps the 69,524 that can be matched by name to a theorem of the first release, whose use counts it needs; the other 3,815 have no use count. Counting each statement once, the list has 68,004 theorems, ordered by the number of declarations of the first release that use each one; 13 are used by 100 or more declarations and 833 by 10 or more. Near the top are topological properties of the adele ring of a number field, used by 181, 174 and 91 declarations. These are facts that the proof needs again and again and that the checks did not find in the base library, and they are candidates for it. A candidate should go through the deeper lookup first, for the reason given above: of 290 cards looked up, 72 turned out to be in the base library already. Repetition is also visible at this step. Four theorems of the proof are judged to be full statements of Hadamard's inequality, in slightly different forms. Among the 81,025 cards, 3,799 have a statement that is word for word that of another card once the name is removed and white space is normalised, and one statement occurs 12 times.

\paragraph{Describe: what does a theorem say?} Every card and each of the 20,000 most used concepts has a description in plain language, and a model of another vendor judges 89.3\% of the card descriptions faithful to the statement. Claude Haiku 5.5 wrote the descriptions and received with each item the definitions it uses and any hypothesis written elsewhere. GPT-6 Luna checked them: it saw the statement and the description and judged whether the description is faithful to the statement and whether it can be read without the rest of the proof. Of the 81,025 card descriptions, 72,330 are judged faithful, 89.3\%, and 48,607 are judged both faithful and readable alone, 60.0\%. Of the descriptions of the 20,000 concepts, 75.8\% are judged faithful and 45.0\% both faithful and readable alone. Concepts are harder to describe than theorems because many of them are built on other concepts of the proof: for concepts built on the base library alone the share that is both faithful and readable alone is 70.9\%, and for concepts built on other concepts of the proof it is 33.3\%. The check is a signal for the reader and no final verdict. We took 200 descriptions that had failed it. Checked again unchanged, 37 pass, so the verdict of the check varies. Rewritten by a model that was given the objection, 76 pass, so the signal can be used to improve the descriptions (Appendix~\ref{app:numbers}). Names show why descriptions are needed: 183 cards are named \code{main} and 123 are named \code{goal1}. The name \code{det\_norm\_le\_prod\_rows} of the theorem of Figure~\ref{fig:spine} does not say what the theorem is, and its description says that it is Hadamard's inequality.

\begin{figure}[t]
\centering
\includegraphics[width=0.5\textwidth]{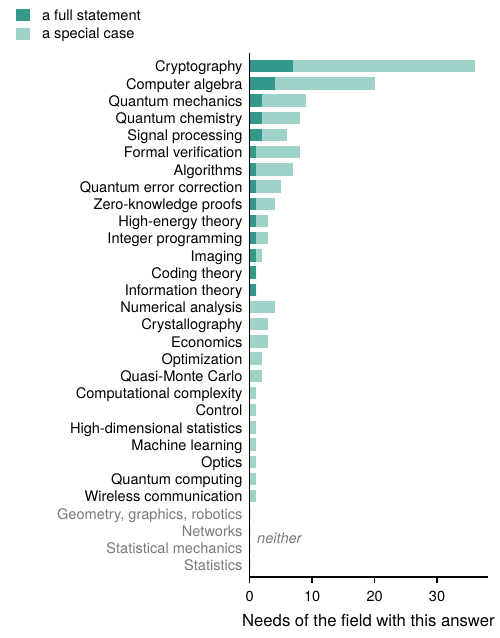}
\caption{The proof holds a full statement for needs of 14 fields, and neither a full statement nor a special case for 4. For each field, the number of needs with a full statement and with a special case; fields in grey have neither. Most fields have 30 needs and cryptography has 69; Table~\ref{tab:allfields} gives all numbers.}
\label{fig:fields}
\end{figure}

\paragraph{Tag: which fields can use it?} Each of the 930 needs of 30 fields has an answer, and for 26 of them, in 14 fields, the answer is a full statement; starting from what the proof relies on gives a further 260 links to 20 fields (Figure~\ref{fig:fields}). The lists of the 30 fields hold 930 needs, about 30 for most fields and 69 for cryptography. For each need we retrieved candidates among the cards, and Claude Haiku 5.5 and GPT-6 Luna each judged the relation of a candidate to the need; a candidate counts only when both accept it.

To learn how reliable the sentences of the lists are, we asked two stronger models, Claude Opus 5.5 and GPT-6.2 Sol, to check every sentence without knowing the view of anyone else. For 881 of the 930 needs both models answered; for 47 only one model gave a verdict that could be read and for 2 neither did, and these 49 count as unchecked: they keep the sentence of the list, are matched with it like every other need, and each has an answer. Both find the sentence correct as written for 344 needs, 39\%. Both find a problem for 373, 42\%, and for 59 of these both find the sentence false as written. For the remaining 164 one model finds a problem. So about four in ten of the facts that a field relies on, when written as one sentence, omit a condition, leave a symbol undefined or are false as written. Where both models found a problem, the sentence was replaced by the precise statement that they proposed. One example is Bendixson's criterion in the list of control theory, written as ``if the divergence is not identically zero and does not change sign, there is no closed orbit'', a form common in textbooks. The sentence is false as written: the divergence can vanish on a disc that holds a closed orbit and be positive outside it. Both stronger models flagged the sentence and gave a counterexample of this kind.

Claude Opus 5.5 judged 344 pairs in doubt again against the Lean statement. Of these, 197 are candidates that only one of the two small models had accepted: after the new judgement 155 are unrelated, about eight in ten, 31 are a lemma only, 10 are a special case and 1 is a full statement. The other 147 are pairs whose need had been replaced by a precise statement: 11 are a full statement, 101 a special case, 23 a lemma only and 12 unrelated.

Of the 930 needs, the final answer is a full statement for 26, a special case for 108, a lemma only for 411 and no match found for 385, which add up to 930. The needs with a full statement lie in 14 fields, most of them in cryptography, with 7, and in computer algebra, with 4. Four fields have neither a full statement nor a special case: computational geometry with graphics and robotics, network science, statistical mechanics, and statistics. Figure~\ref{fig:fields} has a row for each field, and the numbers are in Appendix~\ref{app:numbers}. Some examples follow. A full statement: of the 69 needs of cryptography, 7 have one. Five come from the part of the list on lattices, Hadamard's inequality of Figure~\ref{fig:spine} among them, and two from algebraic number theory: a bound on the norm of an element of a number field, and the Kronecker-Weber theorem. A lemma only: the list of signal processing has the sampling theorem, and what the catalogue holds is the Plancherel identity, from which a good deal of work remains. No match found: for 12 of the 30 needs of control theory the screening found no theorem, and none of the 30 has a full statement; a person from control theory reads this in the first paragraph of the page. A full statement in the proof does not mean that the base library lacks the fact, and the two are reported apart. Of the 26 needs with a full statement, the deeper lookup certifies for 4 that the base library already has the theorem; for 3 it gives a pointer; for 3 the model gave a name that was not found; and for 16 neither run found anything. These numbers add up to 26.

We also checked the answer ``full statement'' with Lean. For each of the 26 needs, GPT-6.2 Sol wrote the need as a Lean statement and a proof of it that may use the theorem of the card, which our script passes as a hypothesis built from the card's statement, so that the model cannot change it. Lean compiled each attempt against the base library alone, with at most three attempts per card and two cards per need. For 19 needs a bridge compiles. For 13 of them it uses the theorem of the proof, among them the Kronecker-Weber theorem. For 6 it does not, so the base library alone proves the Lean statement; the three needs that state Fermat's little theorem are among them. Claude Opus 5.5 judged 18 of the 19 Lean statements faithful to the sentence of the need and one weaker: for Kronecker's first limit formula the Lean statement gives the limit and not the order of the error. For 7 needs no bridge compiled within the attempts. The check cost about 2.3 dollars. Whether a Lean statement says what the field means is for people of the field to confirm.

Starting from what the proof relies on, we asked about 616 items: the 460 named published results, the 56 theorems on levels 0 to 6 of the main line, and the 100 most used definitions of the proof. For each item two models named the fields among the 30 that use it: Claude Haiku 5.5 and GPT-6 Luna for the published results, and Claude Opus 5.5 and GPT-6.2 Sol for the theorems of the main line and the definitions. Both models name the same field in 260 cases, across 20 fields: 173 for published results, 24 for theorems of the main line and 63 for definitions. The 173 links fall on 130 published results, since one result can concern several fields. Examples show what such links hold. The proof proves the main theorem of complex multiplication for imaginary quadratic fields: the $j$-invariant generates the Hilbert class field, and the ideal classes act on it. This is the basis of the method of complex multiplication, by which computational number theory and cryptography construct elliptic curves with a given number of points. It proves Radford's theorem that the shuffle algebra over a field of characteristic zero is the polynomial algebra on the Lyndon words; the shuffle product is the product of the iterated integrals in the Chen-Fliess series of nonlinear control. The models also link the Stone-von Neumann theorem to quantum computing. The proof states it for Heisenberg groups over $p$-adic fields, while quantum computing uses its finite and real forms, so this link points to related mathematics and not to a result to take.
 A result that the proof states is not thereby proved in it. Of the 173 links to published results, in 103 the proof has a theorem with exactly that statement, in 61 it derives the result from hypotheses, and in 9 the result is only stated; the page of a field says which for every link. One example is an inequality between a lattice and its dual, the transference theorem of Banaszczyk, which matters to lattice-based cryptography: the source file defines the proposition and shows that it follows from a more general version, and it does not prove the proposition itself. The pages also state what the main results mean for a field. The main results include the generalised Riemann hypothesis for Dirichlet $L$-functions, and three needs of cryptography are known in the literature under this hypothesis, for example the bound on witnesses in the Miller-Rabin primality test. The proof holds the hypothesis and not these consequences. The facts with a full statement are mostly textbook facts, and for applied work a textbook citation suffices; a person who needs them in a proof assistant finds here a checked formal version and what it must carry along. The mathematics of the proof itself lies on its route and carries the proof's own definitions, and for it the page of a field says where to start reading.

\begin{figure}[t]
\centering
\includegraphics[width=\textwidth]{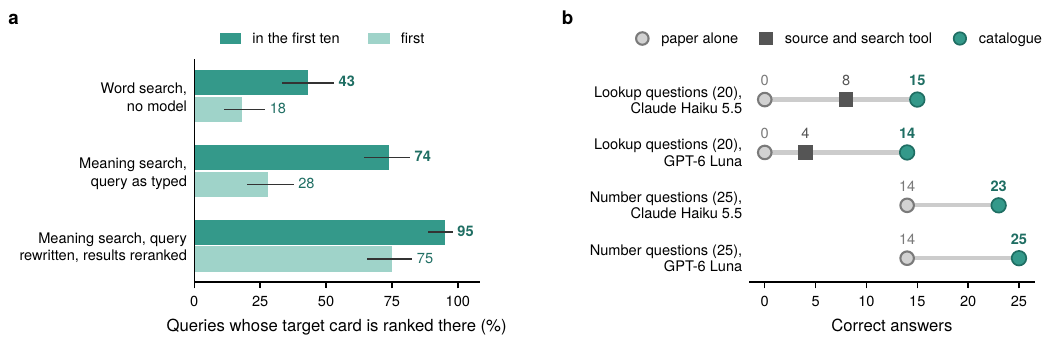}
\caption{Short queries find the target card in the first ten for most targets, and agents answer more lookup questions correctly, and fewer wrongly, with the catalogue than with the source and a search tool. (a) Share of 100 queries for which the target is first and among the first ten, with 95\% intervals. (b) Questions answered correctly by each of two models: with the paper alone, with the source of the proof and a search tool, and with the catalogue. The lookup rows count the 20 lookup questions that the source can answer; the source does not apply to the questions about numbers.}
\label{fig:search}
\end{figure}

\paragraph{Index: how is a theorem found?} A short query finds a card drawn at random among the first ten results in most cases, and AI agents that cannot answer from the paper answer with the catalogue (Figure~\ref{fig:search}). The search test drew 100 cards at random as targets. For each target a model that saw only the statement wrote a short query, and we searched all 81,025 cards with it and recorded the rank of the target. With search by words the target is first for 18\% of the queries and among the first ten for 43\%. With search by meaning and the query as written the shares are 28\% and 74\%; with the query first rewritten into the wording of the library and the first 50 results reordered they are 75\% and 95\%. The queries were written by a model and not by people.

The test of AI agents has 50 questions with known answers, 25 about numbers of this paper and 25 that ask for a specific theorem, answered by two models, Claude Haiku 5.5 and GPT-6 Luna. Given only the paper, both models answer none of the 25 lookup questions. Given the entry file of the catalogue and the query tool, they answer 20 and 19 of the lookup questions and 23 and 25 of the questions about numbers. A stronger baseline gives the models the source of the consolidated version, a tool that searches it with regular expressions and a tool that reads lines, and no catalogue. Of the 25 lookup questions, 20 can be answered from the source; the other 5 ask what the catalogue records. On these 20 the models answer 8 and 4 from the source and 15 and 14 with the catalogue, and they answer wrongly 5 and 9 times from the source and 0 and 2 times with the catalogue. A lookup question costs between about 0.0007 and 0.0016 US dollars. We also tested whether the pack of a field can be used directly: an AI agent that had not seen this project received the pack with its guide and answered questions that an expert of the field would ask. Both models named every full statement in the pack of cryptography and the steps to take a theorem out. As an example of a query, the input \code{determinant bounded by the product of row norms} returns the card of \code{det\_norm\_le\_prod\_rows} as the first result of the search by words; on a machine with only Python installed the first search took 5 seconds.

\begin{figure}[t]
\centering
\includegraphics[width=\textwidth]{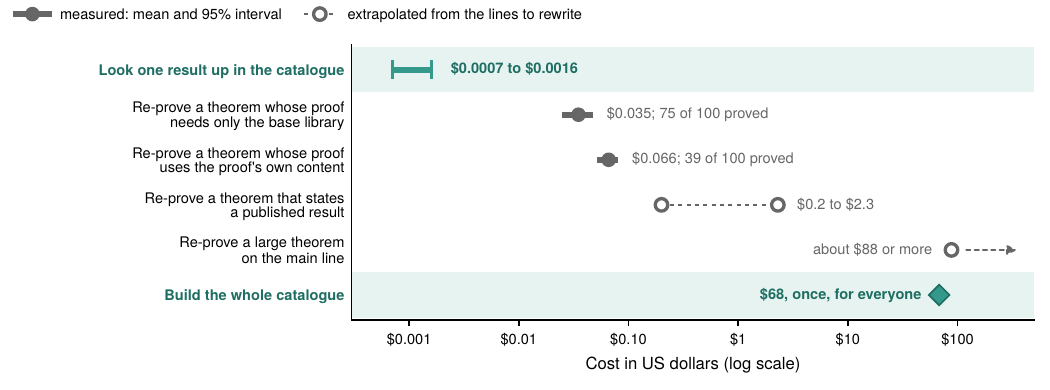}
\caption{Looking a result up costs a fraction of a cent; re-proving one costs from cents to more than the whole catalogue. Cost in US dollars on a logarithmic axis; filled points are measured, with 95\% intervals, and open points are extrapolated.}
\label{fig:cost}
\end{figure}

\paragraph{Cost:} Building the whole catalogue cost about 68 US dollars; looking a result up costs a fraction of a cent, and proving one again costs from a few cents to more than the whole catalogue (Figure~\ref{fig:cost}, Table~\ref{tab:cost}). The cost is that of language models and cloud computation; the time of people is not included. The 68 dollars are the sum of the rows of Table~\ref{tab:cost}, which is the cost of building the catalogue. The tests reported in this section are not included: the measurement of proving theorems again, the test of AI agents and the bridge check. The first step uses no model and runs in 105 seconds on a laptop. Checking the needs with stronger models, judging pairs again and screening the route of the proof together cost about 22 dollars. Writing the descriptions of all cards took an estimated 9 to 25 kilowatt-hours of electricity, less than a thousandth of what producing the proof took in any scenario of Appendix~\ref{app:energy}.

To measure the cost of proving a theorem again, we gave the Lean statement of a theorem to a model, let Lean compile the proof it wrote, returned the errors, and allowed at most 4 attempts: attempts 1 and 2 with Claude Haiku 5.5 and attempts 3 and 4 with Claude Sonnet 5.5, the same for both classes. For theorems whose proof needs only the base library, 75 of 100 were proved, at an average of 0.035 dollars per theorem. For theorems whose proof uses content of the proof, 39 of 100 were proved, at an average of 0.066 dollars per theorem, which is 0.17 dollars for each theorem that was proved. Larger theorems were not measured; extrapolated from the lines to be rewritten, a large theorem of the main line costs about 88 dollars or more.

An example with 200 people puts these numbers side by side. The releaser builds the catalogue once, for about 68 dollars. If 200 people each look up one result at 0.0016 dollars, the total is 0.32 dollars. If 200 people each prove again one large theorem of the main line, at the extrapolated cost of about 88 dollars each, the total is about 17,600 dollars or more. In general, where a lookup gives the same result as a new proof, a catalogue that costs $C$ to build and $l$ per lookup pays for itself, against proving each result again at $r$, after $C/(r-l)$ uses. This holds for a theorem that can be taken out with its proof. The large theorems of the main line carry definitions of the proof and have no card, so for them a lookup does not give what a new proof gives, and the formula does not apply. For the easiest theorems a lookup and a new proof cost about the same, and the value of the catalogue does not lie in saving that amount. It lies in being built once, in answering whether a fact is there, including when it is not, and in making findable the content that is costly to prove again and often is not proved.

{\small\setlength{\tabcolsep}{4pt}
\begin{longtable}{P{0.29}P{0.19}P{0.15}P{0.17}P{0.10}}
\caption{Cost of each step on the case, in US dollars: the unit, the price per unit, the amount on the case and the subtotal. Costs follow the running time and list price of cloud services and the cost that each model call reported. The costs are those reported at the time of the calls and have not been reconciled with the bills; the cost of the second deeper lookup is estimated from its tokens.}\label{tab:cost}\\
\toprule
Step & Unit & Price per unit & Amount on the case & Subtotal \\
\midrule
\endfirsthead
\multicolumn{5}{l}{\emph{Table~\ref{tab:cost}, continued}}\\
\toprule
Step & Unit & Price per unit & Amount on the case & Subtotal \\
\midrule
\endhead
\midrule
\multicolumn{5}{r}{\emph{Continued on the next page}}\\
\endfoot
\bottomrule
\endlastfoot
List & one run & negligible & 1.06 million declarations and 15.3 million dependencies, 105 seconds on a laptop & 0 \\
Check: standalone statements, from source & 1,000 source files & about 0.08 & 58,947 files & about 4.5 \\
Check: overlap, and the proof put back & 1,000 standalone statements & about 0.18 & 81,025 & 14.3 \\
Check: deeper lookup in the base library & one card & about 0.008 & two runs, 280 and 259 cards & 2.2 and about 1 to 2 \\
Describe: standalone theorems & 1,000 theorems & about 0.09 & 81,300 & 7.4 \\
Describe: concepts & 1,000 concepts & about 0.21 & 20,000 & about 4.2 \\
Describe: check of the descriptions & 1,000 descriptions & about 0.05 for cards, about 0.13 for concepts & 81,025 cards and 20,000 concepts & 6.5 \\
Tag: drafting and reviewing the needs & one field & about 0.06 & 30 & 1.9 \\
Tag: retrieval and judgement & one need & about 0.003 & 930 & 3.2 \\
Tag: checking the sentences with stronger models & one need, two models & about 0.02 & 930 & 17.5 \\
Tag: judging pairs in doubt again & one pair & about 0.007 & 344 & 2.3 \\
Tag: starting from the route of the proof & one item, two models & about 0.003 & 616 & 2.1 \\
Index: vectors for search by meaning & 1,000 cards & about 0.01 & 81,025 & 0.7 \\
\midrule
Total & & & & about 68 \\
\end{longtable}}

\paragraph{Lessons:} Running Gleaner on the case showed that the lines of a result are not all of it: 1.3\% of the theorems take a hypothesis that is written elsewhere, and one of them was taken by two models to be Fermat's little theorem until the source showed the condition it carries. A sentence in plain language and a formal statement are different things. About four in ten sentences of the lists are imprecise or false as written, and of the 460 named published results the proof has a theorem with exactly the statement for 190, fewer than half. The checker vouches for the formal sentence only. Even if an AI system formalises a weakened or altered proposition, it has not thereby proved the result that the field meant. Agreement of two models is not correctness: of the candidates that one small model accepted, about eight in ten are unrelated on a second judgement, and some full statements that both small models accepted became special cases once judged against the precise statement.

Whether the base library has a fact cannot be answered by one step of checking, nor by one model: of the 72 cards that the deeper lookup certified, one step had found 7, and a second model certified 30 more than the first. Uses have to be found from the field that uses a fact, and ``no match found'' has to be reported: when we asked two models directly for the use of 300 theorems, both named a use for 4. And the new mathematics of the proof cannot be taken out alone. The main line and the named published results carry many concepts of the proof, and for them the catalogue offers a way in: the levels of the main line, the descriptions of the concepts, and the list of the literature.

\section{Related work}
\label{sec:related}

\paragraph{Studies of the same proof:} This proof was measured by others within weeks of its release: under which conditions a declaration can be removed safely, whether the readable edition was obtained by deletion or by rewriting, which earlier results the proof recombines, and its dependency graph \cite{takamatsu1,takamatsu2,molnar,schiller}. Gleaner uses the published graph and the readable edition and adds what these studies do not give: for every item, what a reader needs in order to reuse it.

\paragraph{Archives and mining of AI-written mathematics:} Lean Pool is an archive of complete formalisations, 211 projects at the time of its report, that AI agents import, keep compatible as Lean and Mathlib change, and optimise \cite{leanpool}. Each project has a card with its authors, its source and its main results in informal words, and an exposition site shows the dependency graph of each project. Lean Pool admits projects under the Apache 2.0 or MIT licence and keeps them usable as wholes. Gleaner works inside one artifact, also one without a licence, and records for each of its items what a reader needs in order to reuse it: whether it can be stated with the base library alone, what must come along, whether the base library has it, and which fields rely on the fact. Xie treats a release of 722 AI-written manuscripts as a mine of mathematical ideas \cite{xie}. From 38 of its 372 problem families, chosen for the prominence of their problems, a model extracts the new lemmas, constructions and proof mechanisms, and each family is recorded with its claim, antecedents and caveats. We share the aim of recovering what such a release holds beside its headline results. That work reads manuscripts in natural language; Gleaner covers every item of a formal artifact, where the checker and the dependencies give exact answers. Work on generating the lemmas that a library lacks runs in the opposite direction to ours \cite{lego}: we recover results that are already proved.

\paragraph{Search for formal theorems:} Retrieval of formal theorems from queries in natural language is an established technique, and we use it unchanged: query rewriting, dense retrieval and reranking, as in LeanSearch and Lean Finder \cite{leansearch,leanfinder}, and search by the shape of a statement as in Loogle \cite{loogle}. These systems were built and evaluated on Mathlib, whose theorems have names and documentation written by people. LeanDojo extracts data from Lean repositories and trains a prover that retrieves premises \cite{leandojo}, and LeanSearch v2 retrieves the set of premises that a whole theorem needs and shows that better retrieval raises the success of a fixed prover \cite{leansearchv2}. We apply the same methods of search to undocumented theorems written by a machine.

\paragraph{Releasing AI-produced mathematics:} The mathematical community has stated what a release of mathematics produced with AI should contain \cite{agmai}, and Klowden and Tao observe that a formally verified proof can still yield little insight into its field, and that validity is only one part of the value of a result \cite[Sections~4.4 and~4.7]{klowdentao}. Our release checklist extends the former, and the catalogue is one concrete answer to the latter.

\paragraph{Documentation of data and software:} Datasheets and data cards record what a user of a dataset needs to know, and a software bill of materials records what a piece of software contains \cite{datasheets,datacards,sbom}. Gleaner does the same for the single items of an artifact. The quality of labels written by language models, and what a check by a second model or by a sample of human judgements can establish, are studied in the literature on data annotation \cite{gilardi}; we report our labels in those terms, with every value attributed to the party that produced it.

\paragraph{By-products of large projects:} The idea that a large effort leaves results of value beside its goal is old. NASA has recorded the technologies that left its programmes for other industries since 1976 \cite{nasa}, and Hilbert is reported to have declined to attack Fermat's problem because it kept producing new mathematics \cite{bell}. What these examples show is that by-products reach others only when someone records them, item by item. Gleaner is that record for artifacts too large for a person to read through.

\section{Conclusion and outlook}
\label{sec:conclusion}

The content of a large AI artifact beside its main result can be turned into a catalogue that others can search, at a small cost, and a releaser can do this at release. NASA recorded the technologies that came out of its missions item by item, and through that record other industries find them. In our case the content on the way to the proof lacks such a record. This paper shows that a program can supply it.

Our approach has the potential to solve this problem for the following reasons, each supported by the case. The parts of the record that matter most need no reader, because the artifact carries what answers them. What must come along is computed from the dependencies; whether an item can be used alone is settled by the checker, and the checker confirms each match with the base library. On the case this gave 81,025 cards, and 58,143 theorems that can be taken out with their proofs. The parts that need language are within the reach of language models on the case, and their errors can be marked: 89.3\% of the descriptions are judged faithful by a second model, and stronger models found the imprecise sentences in the lists. The catalogue makes content findable: agents that answer no lookup question from the paper answer 19 and 20 of 25 with the catalogue, and a person from another field reads one paragraph and has an answer, including ``no match found''. The catalogue is cheap enough for every release: about 68 US dollars for the case, built once for all users, while producing the proof took up to about 1,700 megawatt-hours of electricity. And the approach is not tied to one artifact: it needs declarations, dependencies, a checker and a base library, and the needs of a field are written once and serve every artifact.

If large AI artifacts are released with a catalogue, each large proof leaves to everyone the results proved on its way, and not only its last theorem. The artifacts of Table~\ref{tab:artifacts} all became public in 2026, and those with a sourced size add up to tens of millions of lines, while Mathlib, reviewed line by line, has about two million. At the rate of the case, 13 to 14 of every 100 theorems of such a proof can be written with the base library alone. This is a large stock of content that has been paid for and checked and is waiting to be used. People who work in a proof assistant, and AI agents, look up what exists before they start a proof, and take it out when they find it. A later AI system builds on what an earlier one left, and the same effort reaches further. A person from another field learns on the day of a release whether it holds a fact the field relies on, so that the cost of a problem in pure mathematics becomes a gain for cryptography, control and physics as well. A researcher of the field starts at the 13 theorems at the top of the main line and sees the skeleton of the proof.

\paragraph{A resource that a community maintains and that improves with use:} The needs of a field do not depend on an artifact. Once people of a field have put their list in order, every artifact that is released is answered against it. Catalogues of different artifacts share one format and can be searched together, and the more artifacts there are, the more the joint catalogue resembles a library that everyone shares, in which every result is machine-checked and says where it is and how it is used. The needs with no match found form a list of facts that the fields rely on and that the screening did not find in the proof, and AI proving systems can take it as a target, so that the next effort is aimed at what people need from the start. Everyone can take part: correct a description, review an answer, add a need to the list of a field. Each contribution is small and signed, and it stays (Appendix~\ref{app:data}).

\paragraph{Records written while the work is done, and a measure of what is left for others:} An agent can record, while it proves, what each result must carry along and which result of the literature it corresponds to, and it can state lemmas on the concepts of the base library where possible. The catalogue then exists at the moment the artifact is complete. The numbers measured in this paper can be reported next to the main result: the share of theorems that can be written with the base library alone, the share of named published results that are proved, and the number of needs of the fields with a full statement. With such numbers, systems are compared by what they leave for others as well as by who proves the main result first.

\paragraph{From finding to merging, so that the base library grows with every large artifact:} On the case, 68,004 theorems were not found in the base library, and 833 of them are used by 10 or more declarations of the proof. They are ready candidates. The deeper lookup of this paper is a first step: a model proposes a proof and the checker settles whether the base library already has the fact. Rewriting a result in the style of the base library and removing duplicates then brings these theorems into the base library, where they become a starting point for everyone. When the needs of a field are written as formal statements too, the question whether a theorem states a need can be given to the checker, and the answer becomes as definite as a compilation.

A space mission has space as its destination and leaves to everyone what was built on the way there. We hope that large AI proofs will do the same: with every great theorem that is proved, the hundreds of thousands of results on the way are gathered, recorded, and handed to those who can use them.

\clearpage
\appendix
\begin{center}{\LARGE\bfseries Appendix}\end{center}
\pdfbookmark[0]{Appendix}{appendix}

\section{Requests sent to the models}\label{app:prompts}

Each request is given as it was sent, as the system message of the call; the user message holds the item. They are the texts in the scripts of the public repository, and the script is named with each request. The first request is followed by an example of its input and output.

\paragraph{Describe: a theorem whose statement needs the base library alone} (\code{scripts/describe.py})

\begin{lstlisting}
The user message is the statement of a Lean 4 theorem that uses only the Mathlib library. Write a plain-language description of what the theorem states, as a mathematician would state it in a paper: one or two English sentences giving the hypotheses and the conclusion. Use ordinary mathematical words and, where natural, simple inline formulas; do not use Lean identifiers, do not mention Lean, the theorem's name, type classes or coercions. If the meaning of an object is not clear, describe it by its type. Do not add facts that the statement does not contain. Keep it to at most two sentences and about 60 words, in plain text without dollar signs. Answer with the description only.
\end{lstlisting}

Input: \code{theorem riemannHypothesis : RiemannHypothesis}

Output, as it stands on the card: ``The Riemann Hypothesis holds: every nontrivial zero of the Riemann zeta function, a complex-valued function of a complex variable, lies on the critical line whose real part is one half.''

\paragraph{Describe: any other declaration, with the definitions it depends on as context} (\code{scripts/describe.py})

\begin{lstlisting}
The user message gives one declaration from a Lean 4 library built on Mathlib: a theorem statement or a definition. It may be followed by CONTEXT: other declarations of the same library that the declaration depends on, each given by its text or by a plain-language description.
Write a plain-language description of the declaration, as a mathematician would state it in a paper: one or two English sentences. For a theorem, give the hypotheses and the conclusion. For a definition, say what object is defined and how.
The description must be readable by someone who has never seen this library. Where the declaration uses a notion that is not standard mathematics, say in a few words what that notion is; its name may appear once, in backticks, next to the explanation. If you cannot tell what such a notion is, say that it is a notion of the library and give its name in backticks.
Use ordinary mathematical words and, where natural, simple inline formulas; do not mention Lean, type classes or coercions. Do not add facts that the declaration does not contain. If the meaning of an object is not clear, describe it by its type. Keep it to at most two sentences and about 70 words, in plain text without dollar signs. Answer with the description only.
\end{lstlisting}

\paragraph{Describe: a group of declarations with the same statement set} (\code{scripts/describe.py})

\begin{lstlisting}
The user message describes a group of declarations from a Lean 4 library built on Mathlib. Every member of the group is stated in terms of the same notions of that library, the ANCHORS. You get a description of each anchor, the number of members, and some of the members.
Write one or two English sentences that tell a reader what this group offers: what the anchors are, in a few words, and what kind of facts the members establish about them. The text must be readable by someone who has never seen this library. Do not list member names; an anchor name may appear once, in backticks. Do not add facts that are not in the input. Keep it to about 60 words, in plain text without dollar signs. Answer with the description only.
\end{lstlisting}

\paragraph{Check of a description, by a model of another vendor} (\code{scripts/describe.py})

\begin{lstlisting}
You check a plain-language description of a declaration from a Lean 4 library built on Mathlib. You get the declaration, the full text of the library notions it depends on, and the description.
Answer with JSON only: {"faithful": true or false, "self_contained": true or false, "problem": "<at most 20 words, or empty>"}.
faithful: the description states what the declaration states, with no wrong or invented content. Leaving out technical side conditions is acceptable; a wrong hypothesis, conclusion or object is not.
self_contained: a mathematician who has never seen this library could understand the description; every notion that is not standard mathematics is explained in the description itself, not only named.
\end{lstlisting}

\paragraph{Check of the description of a group} (\code{scripts/describe.py})

\begin{lstlisting}
You check a short description of a group of declarations from a Lean 4 library built on Mathlib. All members are stated in terms of the same library notions, the anchors. You get the full text of the anchors, some member statements, and the description.
Answer with JSON only: {"faithful": true or false, "informative": true or false, "problem": "<at most 20 words, or empty>"}.
faithful: what the description says about the anchors and the members is correct, with nothing invented.
informative: a mathematician who has never seen this library learns from the description what the anchors are and what kind of facts the members establish, beyond the names.
\end{lstlisting}

\paragraph{Tag: drafting the needs of a field} (\code{scripts/field\_profile.py})

\begin{lstlisting}
You write a field profile for catalogues of machine-checked mathematical results. A field profile lists the mathematical facts that people who work in an applied field rely on, so that a catalogue can be searched for them.
The user message names the field, describes its scope, and lists named results taken from an encyclopedia's categories for the field. The list may hold items that are not mathematical facts; ignore those.
Write {n} needs. Each need is one mathematical fact: a theorem, an identity, an inequality or a classification, stated in one or two sentences with its hypotheses and its conclusion, precisely enough that a mathematician could check whether a given theorem states it. Use the words of the field where the field has its own. Cover the mathematics the field uses most, across its areas. Include named results from the list where they are central to the field, and facts that have no name. Do not include algorithms, definitions, conjectures, open problems, hardness assumptions or empirical laws. Do not choose a fact because it is likely to be in some library. Write formulas in plain text, without LaTeX and without backslashes.
Answer with JSON only: {{"needs": [{{"id": "<a letter for the area and a number, such as A1>", "area": "<two to four words>", "need": "<the fact>", "source": "<list, when it is a named result from the list; otherwise a standard textbook or paper: author and short title>"}}]}}.
\end{lstlisting}

\paragraph{Tag: review of the draft by a second model} (\code{scripts/field\_profile.py})

\begin{lstlisting}
You review a field profile: a list of mathematical facts that people who work in an applied field are said to rely on. The user message names the field, its scope, and the needs.
For every need give a verdict. ok: the statement is mathematically correct and the field uses it. reword: it is used in the field but stated wrongly or imprecisely; give the corrected statement. drop: it is not a mathematical fact, it is false, the field does not use it, or it repeats another need.
Then name up to 5 important mathematical facts of the field that the list lacks.
Answer with JSON only: {"reviews": [{"id": "<id>", "verdict": "ok" | "reword" | "drop", "need": "<the corrected statement, only for reword>", "reason": "<at most 15 words, only for reword and drop>"}], "missing": [{"area": "<two to four words>", "need": "<the fact>", "source": "<textbook or paper>"}]}.
\end{lstlisting}

\paragraph{Tag: restating a need for retrieval} (\code{scripts/field\_bridge.py})

\begin{lstlisting}
The user message describes a mathematical fact that practitioners of an applied field rely on, in their words. Answer with JSON only: {"statement": "<the fact in one or two precise sentences of mathematical language>", "lean": "<one Lean 4 theorem statement in Mathlib style for it; statement only, no proof>", "names": [<up to 8 Mathlib identifiers such a statement would contain>]}.
\end{lstlisting}

\paragraph{Tag: judging a candidate against a need (two small models)} (\code{scripts/field\_bridge.py})

\begin{lstlisting}
You decide whether a mathematical statement from a library answers a need of an applied field. You get the NEED, a fact that people working in that field rely on, and a CANDIDATE, a statement from the library with a plain-language description.
Answer with JSON only: {"relation": "direct" | "special_case" | "tool" | "background" | "unrelated", "reason": "<at most 20 words>"}.
direct: the candidate states the needed fact in the generality asked for, or in greater generality.
special_case: the candidate states the needed fact under extra restrictions, or states a part of it.
tool: not the needed fact itself, but a lemma that someone proving or applying the needed fact would use.
background: the same area of mathematics, without a specific connection to the need.
unrelated: otherwise.
\end{lstlisting}

\paragraph{Tag: checking the sentence of a need (two stronger models)} (\code{scripts/check\_needs.py})

\begin{lstlisting}
You check mathematical statements written for a catalogue of the facts that an applied field relies on. Each statement is meant to be a correct, self-contained statement of a known theorem.

Decide whether the statement you are given is correct and complete exactly as written. Look for: a hypothesis that the theorem needs and the statement omits (try to build a counterexample to the statement as written); a symbol or term that is used and not defined; a conclusion stronger than the theorem gives; a statement too vague to be a theorem; two different facts in one statement. Do not object to style, to notation, or to conventions that are standard in the field.

Answer with one JSON object:
{"verdict": "correct" or "imprecise" or "incorrect", "problem": "<empty if correct; otherwise one or two sentences>", "counterexample": "<if incorrect: a concrete counterexample to the statement as written; otherwise empty>", "precise_statement": "<if not correct: the statement with every hypothesis it needs, in one to three sentences; otherwise empty>"}

incorrect: false as written, and you can give a counterexample.
imprecise: true in spirit, but with an undefined symbol, a missing assumption that a careful textbook states, or too vague to be checked.
\end{lstlisting}

\paragraph{Tag: judging a pair in doubt again, against the Lean statement} (\code{scripts/referee.py})

\begin{lstlisting}
You compare a theorem from a formal proof with a mathematical fact that an applied field relies on (a need). You see the need, the Lean 4 statement of the theorem, and a description of the theorem that a model wrote. Judge from the Lean statement; the description can be wrong.

Answer with one JSON object: {"relation": "direct" or "special_case" or "tool" or "unrelated", "reason": "<at most 40 words: what the theorem states and how that differs from the need>"}

direct: the theorem states the need in full, possibly in an equivalent or a more general form. Someone who needs the fact can cite this theorem for it.
special_case: the theorem states the need under extra restrictions, or states only a part of it.
tool: the theorem does not state the need even in a special case, but it is a lemma that a proof of the need would plausibly use.
unrelated: a different subject. Shared words, symbols or objects (a function called v, a matrix, a measure) do not make a relation.

Be strict about direct: every object and hypothesis of the need must be matched.
\end{lstlisting}

\paragraph{Tag: starting from the route of the proof} (\code{scripts/route\_fields.py})

\begin{lstlisting}
You are given one published mathematical result that a very large formal proof in number theory relies on: a title and a description, both written by a model from the formal statement. You are also given a list of applied fields. Say which of these fields use this result, or work with the theory it belongs to, as a person who works in that field would judge.

Answer with one JSON object: {"fields": [{"field": "<identifier from the list>", "use": "result" or "theory", "how": "<one sentence of at most 30 words that names where in the field it is used>"}]}

"result": people in the field use this result itself, possibly in a more special form, and would recognise it by its name or its statement.
"theory": the field does not use this result, but it works with the objects the result is about (for example elliptic curves in cryptography), so the result is of interest there.

Leave a field out when the only connection is general mathematics that both use (linear algebra, measure theory, group theory, analysis). Most results of pure number theory concern no applied field; then answer {"fields": []}. Do not guess, and do not stretch.
\end{lstlisting}

\paragraph{Check: deeper lookup in the base library} (\code{scripts/lookup\_library.py})

\begin{lstlisting}
You compare a Lean 4 theorem from a research project with Mathlib. Input: the statement of the theorem, and declarations of Mathlib that a search found (name, type). You may also name a Mathlib declaration you know that is not in the list. Decide whether Mathlib already has this fact. Answer with one JSON object and nothing else: {"library_name": the Mathlib declaration or null, "relation": "same" | "library_is_more_general" | "library_is_a_special_case" | "none", "proof": a Lean proof of the project statement that starts with `:=`, uses that declaration, has at most 8 lines and no sorry, or null, "note": one sentence}. Say "none" when no Mathlib declaration states the fact, even if Mathlib has the notions.
\end{lstlisting}

\section{The needs with a full statement}\label{app:fields}

Table~\ref{tab:full} lists the 26 needs for which the catalogue holds a full statement. A need is named by its field and by its identifier in the list of the field, such as cryptography L3 for Hadamard's inequality. The sentence of the need is the one on the list of the field, or the precise statement that the stronger models proposed where they found the sentence imprecise. The last column gives the result of the deeper lookup in the base library for the theorems named: certified means that a short proof from the named declaration compiles; a pointer means that the model named a declaration that exists and no short proof compiled. One row needs a remark. The theorem listed for Fermat's little theorem states it in a $p$-adic form for rational numbers; Mathlib has Fermat's little theorem for the integers modulo $p$, and the lookup reports that it has no declaration in the form of the theorem of the proof. The form of the proof implies the usual one in one step: for an integer $a$ not divisible by $p$, the $p$-adic absolute value of $a$ is 1, and the bound says that $p$ divides $a^{p-1}-1$. The bridge check of Section~\ref{sec:results} proves the usual form in Lean from the base library alone. Of the 26 needs, a bridge that uses the theorem of the proof compiles for coding theory D1; computer algebra B2, C2 and D5; cryptography I8, L2, L3 and L4; high-energy theory A1; integer programming C3; quantum chemistry A3 and A4; and quantum mechanics C1. A bridge from the base library alone compiles for algorithms D3, computer algebra C3, cryptography I7, formal verification B2, information theory E4 and zero-knowledge proofs A4. No bridge compiled for cryptography L5 and L8, imaging B2, quantum error correction A3, quantum mechanics R3, and signal processing B2 and E3.

{\footnotesize\setlength{\tabcolsep}{3pt}
\begin{longtable}{>{\raggedright\arraybackslash}p{0.13\textwidth}>{\raggedright\arraybackslash}p{0.40\textwidth}>{\raggedright\arraybackslash}p{0.22\textwidth}>{\raggedright\arraybackslash}p{0.19\textwidth}}
\caption{The 26 needs with a full statement in the proof. A need is named by its field and its identifier in the list of the field.}\label{tab:full}\\
\toprule
Field and need & The need & Theorems of the proof & In the base library \\
\midrule
\endfirsthead
\toprule
Field and need & The need & Theorems of the proof & In the base library \\
\midrule
\endhead
\bottomrule
\endlastfoot
Algorithms and data structures, D3 & Fermat's Little Theorem: If p is a prime number and a is an integer not divisible by p, then a\^{}(p-1) = 1 (mod p). & \code{fermat} & not found \\
Coding theory, D1 & For any full-rank lattice L in R\^{}n and any convex, origin-symmetric body K subset R\^{}n with volume vol(K) $>$ 2\^{}n * det(L), K contains at least one nonzero lattice point of L. & \code{measure\_\allowbreak le\_\allowbreak two\_\allowbreak pow\_\allowbreak mul\_\allowbreak covolume} & pointer: \code{Measure\allowbreak Theory.\allowbreak exists\_\allowbreak ne\_\allowbreak zero\_\allowbreak mem\_\allowbreak lattice\_\allowbreak of\_\allowbreak measure\_\allowbreak mul\_\allowbreak two\_\allowbreak pow\_\allowbreak lt\_\allowbreak measure} \\
Computer algebra and computational number theory, B2 & Every monomial ideal in K[x\_1, ..., x\_n] is generated by finitely many monomials. & \code{Upper\allowbreak Theory.\allowbreak V.\allowbreak Alg.\allowbreak gordan\_\allowbreak dickson} & a name that was not found \\
Computer algebra and computational number theory, C2 & If a prime p divides the product ab of two integers a and b, then p divides a or p divides b. & \code{not\_\allowbreak dvd\_\allowbreak mul'} & certified: \code{Int.\allowbreak Prime.\allowbreak dvd\_\allowbreak mul'} \\
Computer algebra and computational number theory, C3 & If p is a prime number and a is an integer not divisible by p, then a\^{}(p - 1) is congruent to 1 modulo p. & \code{fermat} & not found \\
Computer algebra and computational number theory, D5 & If p is a prime and f(x) is a polynomial of degree d with integer coefficients not all divisible by p, then f(x) = 0 (mod p) has at most d distinct solutions modulo p. & \code{card\_\allowbreak le\_\allowbreak nat\allowbreak Degree\_\allowbreak of\_\allowbreak eval\_\allowbreak eq\_\allowbreak zero}, \code{finite\_\allowbreak and\_\allowbreak ncard\_\allowbreak le\_\allowbreak of\_\allowbreak eval\_\allowbreak eq\_\allowbreak zero} & certified: \code{Polynomial.\allowbreak eq\_\allowbreak zero\_\allowbreak of\_\allowbreak nat\allowbreak Degree\_\allowbreak lt\_\allowbreak card\_\allowbreak of\_\allowbreak eval\_\allowbreak eq\_\allowbreak zero'}; certified: \code{Polynomial.\allowbreak ncard\_\allowbreak root\allowbreak Set\_\allowbreak le} \\
Cryptography, including post-quantum cryptography, I7 & Let K be a number field of degree n and $\sigma$: K $\to$ C\^{}n its canonical embedding, listing all n field embeddings (complex embeddings appear in conjugate pairs). For every x $\in$ K, by the AM-GM inequality applied to the $|$$\sigma$\_i(x)$|$$^2$, $|$N\_\{K/Q\}(x)$|$ = $\prod$\_i $|$$\sigma$\_i(x)$|$ $\le$ ($\|$$\sigma$(x)$\|$$_2$/$\surd$n)\^{}n $\le$ $\|$$\sigma$(x)$\|$$_2$\^{}n. & \code{finrank\_\allowbreak mul\_\allowbreak abs\allowbreak Norm\_\allowbreak rpow\_\allowbreak le\_\allowbreak sum\_\allowbreak sq}, \code{finrank\_\allowbreak mul\_\allowbreak abs\_\allowbreak norm\_\allowbreak rpow\_\allowbreak le\_\allowbreak sum\_\allowbreak sq} & not found \\
Cryptography, including post-quantum cryptography, I8 & (Kronecker-Weber) Every finite abelian extension K of Q, meaning K/Q is finite and Galois with abelian Galois group, is contained in a cyclotomic field Q($\zeta$\_n) for some positive integer n. Equivalently, the maximal abelian extension of Q is the union of all Q($\zeta$\_n). & \code{Upper\allowbreak Theory.\allowbreak V.\allowbreak CF.\allowbreak kw}, \code{Upper\allowbreak Theory.\allowbreak V.\allowbreak CF.\allowbreak kw\allowbreak Hom} & not found \\
Cryptography, including post-quantum cryptography, L2 & If L' $\subseteq$ L are lattices of the same rank n (equivalently, L' has finite index [L : L']), then det(L') = [L : L'] $\cdot$ det(L), where det denotes the covolume. This covolume is the n-dimensional volume of a fundamental parallelepiped in span(L) = span(L'). & \code{covol\_\allowbreak div\_\allowbreak covol\_\allowbreak eq\_\allowbreak rel\allowbreak Index}, \code{covolume\_\allowbreak div\_\allowbreak covolume} and 3 more & pointer: \code{ZLattice.\allowbreak covolume\_\allowbreak div\_\allowbreak covolume\_\allowbreak eq\_\allowbreak rel\allowbreak Index}; pointer: \code{ZLattice.\allowbreak covolume\_\allowbreak div\_\allowbreak covolume\_\allowbreak eq\_\allowbreak rel\allowbreak Index'} \\
Cryptography, including post-quantum cryptography, L3 & Hadamard's inequality: the absolute value of the determinant of a matrix is at most the product of the Euclidean norms of its rows. & \code{det\_\allowbreak norm\_\allowbreak le\_\allowbreak prod\_\allowbreak rows}, \code{hadamard\_\allowbreak det\_\allowbreak le} and 2 more & not found \\
Cryptography, including post-quantum cryptography, L4 & The determinant of the Gram matrix of a lattice basis equals the square of the covolume of the lattice. & \code{covolume\_\allowbreak eq\_\allowbreak sqrt\_\allowbreak det\_\allowbreak gram}, \code{cs\allowbreak Covol\_\allowbreak sq\_\allowbreak eq\_\allowbreak det\_\allowbreak gram} & not found \\
Cryptography, including post-quantum cryptography, L5 & A discrete subgroup of R\^{}n is a free abelian group generated by linearly independent vectors, so its rank is at most n. & \code{exists\_\allowbreak basis\_\allowbreak of\_\allowbreak discrete} & not found \\
Cryptography, including post-quantum cryptography, L8 & Minkowski's first theorem for the Euclidean norm: a lattice of covolume d in dimension n has a nonzero vector of Euclidean norm at most sqrt(n) times d\^{}(1/n). & \code{exists\_\allowbreak ne\_\allowbreak zero\_\allowbreak mem\_\allowbreak norm\_\allowbreak sq\_\allowbreak le\_\allowbreak gram\_\allowbreak det\_\allowbreak div\_\allowbreak rel\allowbreak Index} & not found \\
Formal verification and computer arithmetic, B2 & Fermat's little theorem: If p is a prime number and a is an integer not divisible by p, then a\^{}(p-1) = 1 (mod p). & \code{fermat} & not found \\
High-energy theory, A1 & Kronecker's first limit formula: for E(z,s)=sum' y\^{}s/$|$mz+n$|$\^{}\{2s\}, E(z,s)=pi/(s-1)+2pi(gamma-log2-log(sqrt(y)$|$eta(z)$|$\^{}2))+O(s-1). & \code{tendsto\_\allowbreak real\allowbreak Eisenstein\_\allowbreak sub\_\allowbreak pole} & not found \\
Image processing and tomography, B2 & Poisson summation formula: for any Schwartz function f on R\^{}n and any x in R\^{}n, the sum over k in Z\^{}n of f(x + k) equals the sum over m in Z\^{}n of f\_hat(m) exp(2 pi i m . x). & \code{tsum\_\allowbreak poisson\_\allowbreak pi\_\allowbreak int} & a name that was not found \\
Information theory, E4 & For sequences of length n over a finite alphabet of size $|$X$|$, the number of distinct empirical distributions (type classes) is at most (n + 1)\^{}$|$X$|$. & \code{card\_\allowbreak le}, \code{chi\allowbreak PAux\_\allowbreak card\_\allowbreak adt\_\allowbreak le} & not found \\
Operations research and integer programming, C3 & In any n-dimensional lattice L, there exists a nonzero vector of Euclidean norm at most sqrt(n) * det(L)\^{}(1/n). & \code{exists\_\allowbreak ne\_\allowbreak zero\_\allowbreak mem\_\allowbreak norm\_\allowbreak sq\_\allowbreak le\_\allowbreak gram\_\allowbreak det\_\allowbreak div\_\allowbreak rel\allowbreak Index} & not found \\
Quantum chemistry and molecular symmetry, A3 & If Gamma\_1 and Gamma\_2 are two inequivalent irreducible complex representations of a finite group G and a linear operator A satisfies A Gamma\_1(g) = Gamma\_2(g) A for all g in G, then A = 0. & \code{intertwining\_\allowbreak eq\_\allowbreak zero\_\allowbreak of\_\allowbreak is\allowbreak Empty} & certified: \code{Representation.\allowbreak Is\allowbreak Irreducible.\allowbreak inst\allowbreak Subsingleton\allowbreak Intertwining\allowbreak Map\allowbreak Of\allowbreak Is\allowbreak Empty\allowbreak Equiv} \\
Quantum chemistry and molecular symmetry, A4 & If Gamma is an irreducible complex representation of a finite group G and a linear operator A commutes with Gamma(g) for all g in G, then A is a scalar multiple of the identity operator. & \code{scalar\_\allowbreak of\_\allowbreak commute}, \code{schur\_\allowbreak scalar} & certified: \code{Representation.\allowbreak Is\allowbreak Irreducible.\allowbreak algebra\allowbreak Map\_\allowbreak intertwining\allowbreak Map\_\allowbreak bijective\_\allowbreak of\_\allowbreak is\allowbreak Alg\allowbreak Closed}; pointer: \code{Category\allowbreak Theory.\allowbreak finrank\_\allowbreak endomorphism\_\allowbreak simple\_\allowbreak eq\_\allowbreak one} \\
Quantum error correction, A3 & Stabiliser codespace dimension: Every abelian subgroup S of the n-qubit Pauli group that does not contain -I has order 2\^{}(n-k) for some integer k with 0 $<$= k $<$= n, and its joint +1 eigenspace has dimension 2\^{}k. & \code{heisenberg\_\allowbreak weight\allowbreak Space\_\allowbreak finrank} & not found \\
Quantum mechanics and mathematical physics, C1 & If pi is an irreducible unitary representation of a group G on a complex Hilbert space H and T is a bounded linear operator on H commuting with pi(g) for all g in G, then T is a scalar multiple of the identity operator. & \code{hilbert\_\allowbreak schur}, \code{schur\_\allowbreak bounded} and 1 more & not found \\
Quantum mechanics and mathematical physics, R3 & Let A be a compact self-adjoint operator on a separable infinite-dimensional Hilbert space H. Then H has an orthonormal basis \{$\varphi$\_n\}\_\{n$\in$$\mathbf{N}$\} with A$\varphi$\_n = $\lambda$\_n $\varphi$\_n, each $\lambda$\_n real, and $\lambda$\_n $\to$ 0 as n $\to$ $\infty$. For a general Hilbert space, an orthonormal eigenbasis still exists, with real eigenvalues such that for every $\varepsilon$$>$0 only finitely many basis vectors have $|$$\lambda$$|$$>$$\varepsilon$. & \code{exists\_\allowbreak hilbert\allowbreak Basis\_\allowbreak eigenvectors\_\allowbreak has\allowbreak Sum} & not found \\
Signal processing and time-frequency analysis, B2 & Let f be continuous on R, and suppose $|$f(t)$|$ + $|$f\_hat(t)$|$ $<$= C(1+$|$t$|$)\^{}\{-1-delta\} for some C, delta $>$ 0, where f\_hat(xi) = $\int$ f(x) e\^{}\{-2 pi i x xi\} dx. Then sum\_n f(t+n) = sum\_k f\_hat(k) e\^{}\{2 pi i k t\} for every t in R, and both series converge absolutely. & \code{tsum\_\allowbreak poisson\_\allowbreak pi\_\allowbreak int} & a name that was not found \\
Signal processing and time-frequency analysis, E3 & For any non-zero vector x in C\^{}N with discrete Fourier transform x\_hat in C\^{}N, the cardinalities of their supports satisfy $|$supp(x)$|$ $|$supp(x\_hat)$|$ $>$= N. & \code{card\_\allowbreak le\_\allowbreak card\_\allowbreak mul\_\allowbreak card\_\allowbreak support} & not found \\
Zero-knowledge proofs and blockchain protocols, A4 & For a cyclic subgroup H of F\_q\^{}* of order n, the monic polynomial Z\_H(X) = X\^{}n - 1 vanishes on H and equals the product of (X - h) over all h in H. & \code{X\_\allowbreak pow\_\allowbreak sub\_\allowbreak one\_\allowbreak eq}, \code{split\_\allowbreak of\_\allowbreak units} & pointer: \code{Polynomial.\allowbreak prod\_\allowbreak multiset\_\allowbreak X\_\allowbreak sub\_\allowbreak C\_\allowbreak of\_\allowbreak monic\_\allowbreak of\_\allowbreak roots\_\allowbreak card\_\allowbreak eq}; not found \\
\end{longtable}}

\section{How the data is released, used, maintained and improved}\label{app:data}

This appendix answers how the public data is made useful to readers, easy to use, and open to correction and extension. Each requirement is tied to an item that can be checked before the release.

\paragraph{Useful to readers:} Every question of Table~\ref{tab:data} has a file or a command in the data. Every field of the data says who produced it: computation, the checker, a language model, or a conclusion reached by reading the Lean statement. Descriptions carry the result of their check. The test with AI agents is reported in Section~\ref{sec:results}.

\paragraph{Easy to use:} Table~\ref{tab:entry} lists the entry for each kind of reader, from a browser alone to a local copy of the proof. The identifier of a card is formed from the version and the place of the theorem and does not change when the catalogue is updated. The dataset has a version number and a change log. We tried the entries on a machine that had only Python installed: the first search by words took 5 seconds and returned the theorem of Figure~\ref{fig:spine} first, reading a statement and opening the page of a field worked, the script that takes a theorem out wrote its file of 25 lines, and the small example of the repository ran in 1 second after its three packages were installed.

\begin{table}[h]
\caption{Entries to the data, by what a reader has at hand.}\label{tab:entry}
\small
\begin{tabularx}{\textwidth}{>{\raggedright\arraybackslash}p{0.2\textwidth}Y>{\raggedright\arraybackslash}p{0.27\textwidth}}
\toprule
The reader has & What the reader can do & Entry \\
\midrule
a browser & read the overview, the main line, the list of published results and the page of every field; search and filter the cards on the web page of the dataset & the repository and the dataset page \\
Python & search the cards locally, look up the main line and the named published results & \code{gleaner\_query.py}, standard library only \\
Lean and access to the source of the proof & take a theorem, or the theorems of a file, out with their proofs into a file that imports the base library alone, and compile it & \code{gleaner\_take.py} \\
SQL or a data analysis tool & compute statistics over all cards & \code{cards.parquet} \\
an AI assistant & look things up for a user and answer questions about the numbers of this paper & \code{llms.txt}, \code{facts.json}, the packs of the fields, the query tool \\
an artifact of their own & run Gleaner & \code{examples/tiny}, which runs in seconds and shows the inputs \\
\bottomrule
\end{tabularx}
\end{table}

\paragraph{Open to correction and extension:} Every contribution is small, has a fixed format and is signed (Table~\ref{tab:contrib}). The judgements of models and the conclusions of people are kept in separate files, and a correction does not overwrite the earlier record. The script that generates the facts file checks that every number quoted from a document is still found in its source. The authors maintain the repository and the dataset; a merged correction enters the change log with the name of the contributor.

\begin{table}[h]
\caption{Contributions and where each one is recorded.}\label{tab:contrib}
\small
\begin{tabularx}{\textwidth}{>{\raggedright\arraybackslash}p{0.24\textwidth}Y>{\raggedright\arraybackslash}p{0.3\textwidth}}
\toprule
To do this & Do the following & Recorded in \\
\midrule
review a sample of descriptions or tags & fill in the public sample against the Lean statement: whether the description is faithful and readable alone, and the relation of theorem and need & the review tables described in \code{docs/review.md} \\
report a wrong description or answer & use the template: the card, what is wrong, and the reason & \code{corrections.csv} \\
review the page of a field & note what is wrong or missing on the page & \code{fields/reviews.csv}, printed on the page next to the item \\
review an answer & read the Lean statement and add a row & \code{reviewed\_answers.csv} \\
extend or correct the needs of a field & edit the list of the field, with a source for every need & the files under \code{profiles/} \\
confirm that the base library has a result & give the name of the declaration, or a short proof that compiles & \code{tags/library\_lookup.csv} and the card field \code{library\_match} \\
add a new kind of artifact & write the table of declarations and the table of dependencies as specified & \code{docs/spec.md}, \code{examples/} \\
\bottomrule
\end{tabularx}
\end{table}

\paragraph{Participants:} Table~\ref{tab:participants} lists how each kind of participant uses Gleaner and its catalogues and what each can contribute. The conclusions of Gleaner do not depend on contributions; contributions make the catalogue cover more and err less.

\begin{table}[h]
\caption{How each kind of participant uses Gleaner and its catalogues, and what each can contribute.}\label{tab:participants}
\small
\begin{tabularx}{\textwidth}{>{\raggedright\arraybackslash}p{0.22\textwidth}YY}
\toprule
Participant & Use & Possible contribution \\
\midrule
Releasers of artifacts (AI laboratories, formalisation teams) & run Gleaner at release and publish the catalogue with the artifact; go through the release checklist & the dependencies, a licence and the computation that was used; support for a new kind of artifact \\
Maintainers of the base library & choose candidates from the list of theorems not found in the base library, which is ordered by use; avoid duplicates with the overlap results & confirm or reject that the base library already has a result; mark the results that the library wants \\
Researchers of the artifact's field & read the main line, the concepts and the list of published results & correct descriptions; check whether a named proposition matches the result in the literature \\
Researchers and engineers of other fields & open the page of their field and read the answer for each need & extend and correct the needs of their field; review answers \\
Builders of proving systems and AI research systems & take the needs with no match found as targets; use the catalogue to test retrieval, re-proving and autoformalisation & newly proved results; stronger overlap checks; catalogues of their own artifacts \\
Developers of AI agents & let agents look things up through the entry files and the query tool & questions that an agent could not answer, as test items for the next version \\
\bottomrule
\end{tabularx}
\end{table}

\section{Estimate of the electricity used to produce the proof}\label{app:energy}

How much computation the proof of the Riemann Hypothesis took has not been published, so this appendix gives an estimate. Every input is a public figure, and a reader can repeat the calculation with other assumptions. The estimate gives the size of the cost named in the introduction, and Section~\ref{sec:results} compares it with the cost of Gleaner.

\paragraph{Method:} The estimate is a product: electricity equals the number of tokens that the model wrote, called output tokens, times the electricity per output token. A token is the unit in which a language model reads and writes text, about three quarters of an English word. Strubell, Ganesh and McCallum estimated the energy of training language models in the same way, as a measured rate times the amount of computation, where the energy had not been reported \cite{strubell}. The number of output tokens of this proof is not public, so we infer it from comparable work for which it is (Table~\ref{tab:tokens}). For the formalisation of Fermat's Last Theorem, about 6 billion output tokens produced 13 million lines, about 460 output tokens for each line that was kept. Writing out the final files of the proof of the Riemann Hypothesis once takes 614,002,830 tokens, about 35 per line. The number of tokens in the final files of Fermat's Last Theorem is not published; if its lines take as many tokens as those of the proof of the Riemann Hypothesis, the work on Fermat's Last Theorem used about 13 times the tokens of its final text, and the rest is reasoning, failed attempts and rewriting.

\begin{table}[h]
\caption{Comparable work with a published number of output tokens.}\label{tab:tokens}
\small
\begin{tabularx}{\textwidth}{>{\raggedright\arraybackslash}p{0.27\textwidth}YY}
\toprule
Work & Published figures & Source \\
\midrule
Formalisation of Fermat's Last Theorem (Anthropic, 4 September 2026) & about 6 billion output tokens; 13 million lines of Lean; 11 days; dozens of agents & \cite{flt} \\
Finite-time blow-up for the forced Navier-Stokes equations (OpenAI, 8 September 2026) & about 130 billion output tokens; about ten thousand agents; 88 hours & \cite{openains,gusev} \\
Proportion of zeros of the zeta function on the critical line (Anthropic, August 2026) & about 31 million output tokens & \cite{zeta} \\
Proof of the Riemann Hypothesis (the case of this paper) & no published number of tokens; 17.4 million lines; about six weeks by the timeline in the author's note; 614,002,830 tokens to write the final files once & \cite{alpoge,tokens} \\
\bottomrule
\end{tabularx}
\end{table}

\paragraph{Electricity per output token:} We count total electricity: for every token that an agent writes, it reads its context again and again and reasons, and all of that is charged to the output token. A public measurement gives about 13 milliwatt-hours per output token, with a range of 5.5 to 26 (Table~\ref{tab:perToken}). Two further public records serve as checks. They use another conversion, which assumes that electricity is proportional to list price and multiplies the electricity of text generation alone by the ratio of the total cost to the cost of the output tokens. Both checks fall inside the range of 5.5 to 26.

\begin{table}[h]
\caption{Inputs for the electricity per output token.}\label{tab:perToken}
\small
\begin{tabularx}{\textwidth}{>{\raggedright\arraybackslash}p{0.25\textwidth}>{\raggedright\arraybackslash}p{0.2\textwidth}Y}
\toprule
Input & Value & Source and derivation \\
\midrule
Total electricity per output token of an agent at work & about 13 milliwatt-hours, range 5.5 to 26 & A record of eight weeks of use of a coding agent: 3.2 billion tokens processed, of which about 0.4\% were written by the model, and an estimated 170 kilowatt-hours, range 70 to 330. Dividing 170 kilowatt-hours by about 12.8 million output tokens gives the value \cite{hausfather} \\
For comparison: text generation alone & about 1.0 milliwatt-hour & A median of 0.31 watt-hours for a query with 300 output tokens to a large model \cite{oviedo} \\
Check: 16 agents writing a C compiler on their own & total cost 5.7 times the cost of the output tokens, hence about 5.9 milliwatt-hours & About 2 billion input tokens and 140 million output tokens for just under 20,000 US dollars \cite{ccompiler}; we take the list price of 25 dollars per million output tokens \\
Check: a two-month physics computation done by agents & total cost about 11 times the cost of the output tokens, hence about 11 milliwatt-hours & \cite{camarda} \\
\bottomrule
\end{tabularx}
\end{table}

\paragraph{Result:} The central values of the three scenarios of Table~\ref{tab:scenarios} are about 107, 297 and 1,727 megawatt-hours, so by our central estimates producing the proof took up to about 1,700 megawatt-hours of electricity; the lowest value of the estimate is about 44. An average US household uses about 10,500 kilowatt-hours a year \cite{eia}. The lowest value, 44 megawatt-hours, combines the scenario with the fewest tokens and the lowest electricity per token, 5.5 milliwatt-hours, which is close to the 5.9 of the check on agents that ran on their own. The scenario with the fewest tokens takes the tokens per line of the formalisation of Fermat's Last Theorem. That work wrote down a known proof, while this one also had to find the proof, so its tokens per line are unlikely to be lower. Counting text generation alone, the same scenario gives 8 megawatt-hours. The scenarios rest on different grounds. The first uses a ratio from the same laboratory, the same language and an artifact of similar size. The second assumes that the output rate of the work on Fermat's Last Theorem was kept up for the 41 days of the timeline in the author's note. The third takes the tokens of a run by another laboratory that searched for a new proof, and shows how many tokens such a search can take. The estimate leaves out the training of the models and the compilation by people who verified the proof.

\begin{table}[h]
\caption{Estimated electricity for producing the proof of the Riemann Hypothesis, in megawatt-hours. The range uses 5.5 and 26 milliwatt-hours per output token.}\label{tab:scenarios}
\small
\begin{tabularx}{\textwidth}{Yrrrr}
\toprule
Scenario & Output tokens & Electricity & Range & US households, one year \\
\midrule
Tokens per line as for Fermat's Last Theorem & 8.0 billion & about 107 & 44 to 207 & about 10 \\
The output rate of that work, kept up for six weeks & 22.4 billion & about 297 & 122 to 577 & about 28 \\
As many tokens as the Navier-Stokes run & 130 billion & about 1,727 & 711 to 3,352 & about 164 \\
\bottomrule
\end{tabularx}
\end{table}

\paragraph{The same method applied to Gleaner:} Writing the 81,300 descriptions produced 8.6 million output tokens. At 1.0 milliwatt-hour per output token this is about 9 kilowatt-hours. Counting 0.31 watt-hours per query instead gives 25 kilowatt-hours, which is high, because a query of ours has about 106 output tokens and goes to a smaller model. The first step runs for 105 seconds on a laptop. Together this is less than a thousandth of the electricity of the proof in every scenario. A releaser who publishes the number of tokens that an artifact took allows others to replace the estimate by the actual figure, and the release checklist of Section~\ref{sec:framework} asks for it.

\section{Entry points for AI agents}\label{app:agents}

This appendix answers how an AI agent that has never seen this paper obtains what it needs in few steps. The entry files lie at the root of the repository and of the dataset, and each one fits into a single input of a model (Table~\ref{tab:agentfiles}). What is written for agents is ordinary visible text that says where the files are and how to query them.

\begin{table}[h]
\caption{Entry files for AI agents.}\label{tab:agentfiles}
\small
\begin{tabularx}{\textwidth}{>{\raggedright\arraybackslash}p{0.3\textwidth}YY}
\toprule
File & Content & An agent uses it to \\
\midrule
\code{llms.txt}, \code{AGENTS.md} & what Gleaner and this data are, with links to the files below & read first and learn where to look \\
\code{facts.json} & every number of the paper: identifier, value, unit, definition, numerator and denominator, source file, script & answer what a number is and how it was computed \\
\code{schema.json} & name, type and definition of every field of a card & read cards and write filters \\
the pages under \code{fields/} and the packs under \code{fields/packs/} & every need of a field, the theorems that answer it, the reason and the link & answer whether a fact that a field relies on is there \\
\code{concepts\_top1000.md} & the 1,000 most used concepts with descriptions & answer what the proof introduces \\
\code{ATLAS.md} & the proof at a glance: size, folders, main line, named published results, concepts, results by field & read second and learn what the proof holds \\
\code{main\_line.md} & the number of theorems on each level; title and description of the theorems on levels 0 to 6 & answer how the proof proceeds \\
\code{published/statements.md} & the 460 named published results: title, description, area, how the proof states each & answer which published theorems the proof uses \\
\code{tags/field\_needs.csv} & the 930 needs with their answers & answer whether a field has a statement, including ``nothing'' \\
\code{cards.parquet} & the 81,025 cards & query by search, by filter or with SQL, the query language of databases \\
\bottomrule
\end{tabularx}
\end{table}

An entry of the facts file has the following form.

\begin{lstlisting}
{"id": "standalone_theorem_share", "value": 13.5, "unit": "percent",
 "definition": "Theorems of the first release whose statement set is empty, out of all its theorems.",
 "numerator": 111239, "denominator": 825378,
 "source": "results/riemann-hypothesis-first-release/summary.json", "script": "scripts/gleaner_core.py"}
\end{lstlisting}

Each way of querying comes with an example that an agent can adapt. The commands below search by words, print the Lean statement of a theorem, list the needs of a field with their answers, look up the named published results, print a level of the main line, and return a number of the paper by its identifier.

\begin{lstlisting}
python scripts/gleaner_query.py search "determinant bounded by the product of row norms"
python scripts/gleaner_query.py statement det_norm_le_prod_rows
python scripts/gleaner_query.py field cryptography
python scripts/gleaner_query.py published "local Langlands"
python scripts/gleaner_query.py mainline --level 4
python scripts/gleaner_query.py fact standalone_theorem_share
\end{lstlisting}

The dataset page offers search and filters in the browser, and an agent can call the same search and filters as web addresses that return the matching cards:

\begin{flushleft}\small
\url{https://datasets-server.huggingface.co/search?dataset=gleaner-project/riemann-hypothesis-cards&config=default&split=train&query=Hadamard&offset=0&length=10}\\[2pt]
\url{https://datasets-server.huggingface.co/filter?dataset=gleaner-project/riemann-hypothesis-cards&config=default&split=train&where="proof_standalone"=true&offset=0&length=10}
\end{flushleft}

The test of Section~\ref{sec:results} confirms that these entries work: an agent first answers from the paper alone and then with the entry file and the query tool, and we report the questions answered correctly.

\section{A second case: a code base written by AI agents}\label{app:code}

To see whether the framework depends on proofs, we ran its first step on a code base that AI agents wrote. The code base is the public TypeScript project agent-orchestrator as of 25 February 2026, under the MIT licence, whose commits name the model that wrote them \cite{composio}. A declaration is a top-level declaration of a source file, and the TypeScript compiler resolves every reference. The signature of a function plays the role of a statement and its body the role of a proof.

The first step runs on the code base unchanged, and as in the proof, few concepts carry most of the content. From 87 source files with 18,528 lines the step obtains 536 declarations and 1,242 dependencies in half a second. Of 300 functions, 155, which is 51.7\%, have a signature that needs only types of the language and of third-party libraries. The code base introduces 117 concepts, and for 75\% of the grouped declarations the statement set holds one of the 10 most used concepts. The steps describe, tag and index work on text and apply to another kind of artifact as they are; the step check uses the checker of that kind of artifact (Table~\ref{tab:kinds}).

\begin{table}[h]
\caption{What each term of the framework is in a Lean proof and in a code base.}\label{tab:kinds}
\small
\begin{tabularx}{\textwidth}{>{\raggedright\arraybackslash}p{0.25\textwidth}YY}
\toprule
In the framework & In a Lean proof & In a code base \\
\midrule
declaration & definition or theorem & function, type, class or constant \\
statement and proof & the statement of a theorem and its proof & the signature of a function and its body \\
dependencies & references recorded by the compiler & references resolved by the compiler \\
base library & Mathlib & the standard library of the language and third-party libraries \\
checker & the Lean compiler & the compiler and the tests \\
named published result & a definition whose type is a proposition & an interface or a specification \\
\bottomrule
\end{tabularx}
\end{table}

\section{Full numbers of the case study}\label{app:numbers}

The figures of the main text give the main statistics; this appendix gives the tables behind them. Every number is also in the public data (Appendix~\ref{app:agents}).

\paragraph{List:} Besides the 111,239 standalone theorems, 124,227 theorems need only definitions that are built directly from the base library, and together these theorems are 28.5\% of all theorems. Among the 460 named published results, 190 have a theorem with exactly the statement and 207 a theorem that derives the result from hypotheses. The name of 133 of them contains the name of an author or of a theorem, in about 70 groups, and the median number of concepts of the proof that such a proposition needs in order to be written is 63.

\paragraph{Check:} On 15,279 statements that could be matched between the first release and the consolidated version, the check from source and the dependency table agree for 99.8\%. In a separate random sample of 500 standalone statements the search of the library proved 5.2\% and one step of automation a further 4.0\%, close to the 4.7\% and 4.7\% on all cards. For 1,206 cards one of the automation steps exceeded its time budget; a second run with four times the budget proved none of them, and 462 still exceeded it. These outcomes are recorded on the cards.

\paragraph{Tag:} Table~\ref{tab:allfields} gives the answers for every field. Under the reading in which acceptance by one of the two small models suffices, and without the pairs that were judged again, the numbers are 26 full statements, 229 special cases, 525 lemma only and 150 no match found; the main text uses the stricter reading.

{\footnotesize\setlength{\tabcolsep}{3pt}
\begin{longtable}{P{0.26}R{0.087}R{0.087}R{0.087}R{0.087}R{0.087}R{0.087}R{0.087}}
\caption{For each field, the number of needs by their best answer, and the links from the route of the proof that both models named: links in which the field uses the result itself, and links in which the field works with the theory the result belongs to.}\label{tab:allfields}\\
\toprule
Field & Needs & Full statement & Special case & Lemma only & No match found & Route: result & Route: theory \\
\midrule
\endfirsthead
\multicolumn{8}{l}{\emph{Table~\ref{tab:allfields}, continued}}\\
\toprule
Field & Needs & Full statement & Special case & Lemma only & No match found & Route: result & Route: theory \\
\midrule
\endhead
\midrule
\multicolumn{8}{r}{\emph{Continued on the next page}}\\
\endfoot
\bottomrule
\endlastfoot
Cryptography, including post-quantum cryptography & 69 & 7 & 29 & 27 & 6 & 4 & 61 \\
Computer algebra and computational number theory & 30 & 4 & 16 & 7 & 3 & 19 & 73 \\
Quantum mechanics and mathematical physics & 30 & 2 & 7 & 11 & 10 & 6 & 18 \\
Quantum chemistry and molecular symmetry & 30 & 2 & 6 & 12 & 10 & 1 & 2 \\
Signal processing and time-frequency analysis & 30 & 2 & 4 & 15 & 9 & 0 & 3 \\
Formal verification and computer arithmetic & 30 & 1 & 7 & 5 & 17 & 0 & 0 \\
Algorithms and data structures & 30 & 1 & 6 & 12 & 11 & 1 & 1 \\
Quantum error correction & 29 & 1 & 4 & 10 & 14 & 1 & 1 \\
Zero-knowledge proofs and blockchain protocols & 28 & 1 & 3 & 15 & 9 & 0 & 0 \\
High-energy theory & 29 & 1 & 2 & 15 & 11 & 9 & 28 \\
Operations research and integer programming & 30 & 1 & 2 & 12 & 15 & 1 & 0 \\
Image processing and tomography & 30 & 1 & 1 & 14 & 14 & 0 & 0 \\
Coding theory & 29 & 1 & 0 & 14 & 14 & 2 & 1 \\
Information theory & 30 & 1 & 0 & 11 & 18 & 0 & 0 \\
Numerical analysis and scientific computing & 30 & 0 & 4 & 17 & 9 & 2 & 1 \\
Crystallography and solid-state physics & 29 & 0 & 3 & 20 & 6 & 3 & 0 \\
Economics and game theory & 30 & 0 & 3 & 14 & 13 & 0 & 0 \\
Optimization & 30 & 0 & 2 & 18 & 10 & 0 & 0 \\
Quasi-Monte Carlo methods and pseudorandom numbers & 29 & 0 & 2 & 14 & 13 & 1 & 0 \\
Computational complexity and pseudorandomness & 30 & 0 & 1 & 7 & 22 & 0 & 0 \\
Control theory and dynamical systems & 30 & 0 & 1 & 17 & 12 & 0 & 1 \\
High-dimensional statistics and random matrices & 30 & 0 & 1 & 7 & 22 & 1 & 3 \\
Machine learning theory & 30 & 0 & 1 & 13 & 16 & 2 & 0 \\
Optics and wave physics & 30 & 0 & 1 & 20 & 9 & 4 & 2 \\
Quantum computing and quantum algorithms & 29 & 0 & 1 & 11 & 17 & 1 & 4 \\
Wireless communication & 30 & 0 & 1 & 16 & 13 & 0 & 0 \\
Computational geometry, computer graphics and robotics & 29 & 0 & 0 & 13 & 16 & 0 & 0 \\
Network science and spectral graph theory & 30 & 0 & 0 & 13 & 17 & 0 & 0 \\
Statistical mechanics & 30 & 0 & 0 & 11 & 19 & 0 & 1 \\
Statistics & 30 & 0 & 0 & 20 & 10 & 2 & 0 \\
\midrule
Total & 930 & 26 & 108 & 411 & 385 & 60 & 200 \\
\end{longtable}}

\paragraph{Describe:} Table~\ref{tab:rewrite} reports the test in which descriptions that had failed the check were checked again and rewritten. The same description, checked twice, can receive a different verdict, which is why the result of the check is a signal for the reader. Rewriting raises the share that passes by 24 and 15 percentage points over checking again unchanged.

\begin{table}[h]
\caption{Rewriting descriptions that failed the check. The sample is 100 descriptions of concepts and 100 descriptions of cards, drawn at random from those that failed. The rewriting model received the source, the description and the objection; the check used the same checking model.}\label{tab:rewrite}
\small
\begin{tabularx}{\textwidth}{Yrr}
\toprule
 & Concepts, 100 & Cards, 100 \\
\midrule
First check: not faithful & 45 & 27 \\
First check: faithful, and not readable without the proof & 55 & 73 \\
The same description checked again: passes on both counts & 13 & 24 \\
After rewriting: passes on both counts & 37 & 39 \\
After rewriting: faithful & 73 & 72 \\
\bottomrule
\end{tabularx}
\end{table}

\paragraph{Cost of proving a theorem again:} Table~\ref{tab:reprove} gives the cost by class of theorem and Table~\ref{tab:people} the comparison for one person and for 200 people. The unit is one theorem whose Lean statement is given. The first two rows of Table~\ref{tab:reprove} are measured on 100 theorems each, with at most 4 attempts per theorem, attempts 1 and 2 with Claude Haiku 5.5 and attempts 3 and 4 with Claude Sonnet 5.5. The other rows are extrapolated from the number of lines to be rewritten, which are the lines of the theorem and of the declarations in its proof set, at 0.0018 dollars per line, the cost per line of the proofs found in the first class. The measured classes hold 111,230 of the 111,239 standalone theorems of Section~\ref{sec:results}; the other 9 have a proof set of more than 3,000 declarations and are counted in the last row.

\begin{table}[h]
\caption{Cost in US dollars of proving one theorem again with a language model, by class of theorem of the first release.}\label{tab:reprove}
\small
\begin{tabularx}{\textwidth}{Yr>{\raggedright\arraybackslash}p{0.17\textwidth}>{\raggedright\arraybackslash}p{0.24\textwidth}>{\raggedright\arraybackslash}p{0.2\textwidth}}
\toprule
Class & Theorems & Lines to rewrite, median and mean & Cost of one theorem & Basis \\
\midrule
Standalone, and the proof needs only the base library & 77,301 & 8 and 13 & mean 0.035, median 0.003; 0.047 for each theorem proved & measured on 100, 75 proved; 95\% interval of the mean 0.025 to 0.047 \\
Standalone, and the proof uses content of the proof & 33,929 & 47 and 125 & mean 0.066, median 0.035; 0.17 for each theorem proved & measured on 100, 39 proved; 95\% interval of the mean 0.052 to 0.080 \\
Theorems of the folder \code{PublishedTheorems} whose proof set has at most 3,000 declarations (4,935 of the 5,039 in the folder) & 4,935 & 121 and 1,277 & about 0.2 and about 2.3 & extrapolated \\
Theorems whose proof set has more than 3,000 declarations, among them the large theorems of the main line and the other 104 theorems of that folder & 29,956 & 49,059 or more, at 16.35 lines per declaration & about 88 or more & extrapolated estimate of the lowest cost \\
\bottomrule
\end{tabularx}
\end{table}

\begin{table}[h]
\caption{What one person and 200 people spend, in US dollars, counting language models and cloud computation only.}\label{tab:people}
\small
\begin{tabularx}{\textwidth}{Yrr}
\toprule
 & One person & 200 people \\
\midrule
The catalogue, built once by the releaser & 68 & 68 \\
No public catalogue, and each person builds one & 68 & 13,600 \\
Each looks up one result (an agent with the query tool) & 0.0016 & 0.32 \\
Each proves again one theorem of the easiest class (measured) & 0.035 & about 7 \\
Each proves again one standalone theorem whose proof uses content of the proof (measured) & 0.066 & 13.2 \\
Each proves again one theorem of \code{PublishedTheorems} (extrapolated) & about 2.3 & about 460 \\
Each proves again one large theorem of the main line (extrapolated, lowest cost) & about 88 or more & about 17,600 or more \\
\bottomrule
\end{tabularx}
\end{table}

\end{document}